\pdfoutput=1

\documentclass[a4paper,fleqn]{cas-dc}
\usepackage[T1]{fontenc}
\usepackage{microtype,etoolbox}
\usepackage[authoryear]{natbib}
\usepackage{float}
\usepackage{graphicx}

\usepackage{xcolor}
\usepackage{url}
\usepackage{algorithm}
\usepackage{algpseudocode}
\usepackage{subcaption}
\usepackage{tikz}
\usepackage{pgfplots}
\pgfplotsset{compat=1.18}
\usepackage{booktabs}
\usepackage{tabularx}
\usepackage{array}
\usepackage{multirow}
\usepackage{threeparttable}
\usepackage{makecell}
\usepackage[section]{placeins}
\usepackage{cleveref}

\newcommand{\pmt}[2]{#1 $\pm$ #2}
\newcommand{\dci}[3]{#1{\scriptsize\,[#2, #3]}}
\newcommand{\best}[1]{\textbf{#1}}
\newcommand{\second}[1]{\underline{#1}}

\def\tsc#1{\csdef{#1}{\textsc{\lowercase{#1}}\xspace}}
\tsc{WGM}
\tsc{QE}
\tsc{EP}
\tsc{PMS}
\tsc{BEC}
\tsc{DE}

\newcommand{\EffParams}{29.0}
\newcommand{\EffMACs}{28.7}
\newcommand{\EffCragTTA}{1.02}
\newcommand{\EffGlasTTA}{0.25}
\newcommand{\PreGlaSLoss}{0.221}
\newcommand{\PreGlaSBase}{0.320}
\newcommand{\PreCRAGLoss}{0.255}
\newcommand{\PreCRAGBase}{0.315}
\newcommand{\ProbeGlaSIN}{67.5}
\newcommand{\ProbeGlaSINT}{67.5}
\newcommand{\ProbeGlaSINBgT}{65.3}
\newcommand{\ProbeGlaSINCtT}{0.3}
\newcommand{\ProbeGlaSJTwo}{79.4}
\newcommand{\ProbeGlaSJTwoT}{79.4}
\newcommand{\ProbeGlaSJTwoBgT}{77.0}
\newcommand{\ProbeGlaSJTwoCtT}{1.8}
\newcommand{\ProbeGlaSBCP}{79.3}
\newcommand{\ProbeGlaSBCPT}{79.3}
\newcommand{\ProbeGlaSBCPBgT}{76.8}
\newcommand{\ProbeGlaSBCPCtT}{2.0}
\newcommand{\ProbeGlaSPhikon}{84.3}
\newcommand{\ProbeGlaSOurs}{83.8}
\newcommand{\ProbeGlaSOursT}{83.8}
\newcommand{\ProbeGlaSOursBgT}{\textbf{81.4}}
\newcommand{\ProbeGlaSOursCtT}{1.9}
\newcommand{\ProbeCRAGIN}{57.6}
\newcommand{\ProbeCRAGINT}{57.6}
\newcommand{\ProbeCRAGINBgT}{70.4}
\newcommand{\ProbeCRAGINCtT}{0.0}
\newcommand{\ProbeCRAGJTwo}{67.2}
\newcommand{\ProbeCRAGJTwoT}{67.2}
\newcommand{\ProbeCRAGJTwoBgT}{77.8}
\newcommand{\ProbeCRAGJTwoCtT}{0.6}
\newcommand{\ProbeCRAGBCP}{74.6}
\newcommand{\ProbeCRAGBCPT}{74.6}
\newcommand{\ProbeCRAGBCPBgT}{82.5}
\newcommand{\ProbeCRAGBCPCtT}{0.8}
\newcommand{\ProbeCRAGPhikon}{80.3}
\newcommand{\ProbeCRAGOurs}{78.7}
\newcommand{\ProbeCRAGOursT}{78.7}
\newcommand{\ProbeCRAGOursBgT}{85.4}
\newcommand{\ProbeCRAGOursCtT}{1.0}
\newcommand{\TestBaseGlaSFMean}{86.76}
\newcommand{\TestBaseGlaSFPm}{1.14}
\newcommand{\TestBaseGlaSDiceMean}{85.32}
\newcommand{\TestBaseGlaSDicePm}{0.90}
\newcommand{\TestBaseGlaSHDMean}{82.7}
\newcommand{\TestBaseGlaSHDPm}{5.9}
\newcommand{\TestBaseCRAGFMean}{81.05}
\newcommand{\TestBaseCRAGFPm}{1.09}
\newcommand{\TestBaseCRAGDiceMean}{82.23}
\newcommand{\TestBaseCRAGDicePm}{1.30}
\newcommand{\TestBaseCRAGHDMean}{212.9}
\newcommand{\TestBaseCRAGHDPm}{16.9}
\newcommand{\TestOursGlaSFMean}{87.27}
\newcommand{\TestOursGlaSFPm}{0.71}
\newcommand{\TestOursGlaSDiceMean}{86.26}
\newcommand{\TestOursGlaSDicePm}{0.57}
\newcommand{\TestOursGlaSHDMean}{76.6}
\newcommand{\TestOursGlaSHDPm}{3.6}
\newcommand{\TestOursCRAGFMean}{82.36}
\newcommand{\TestOursCRAGFPm}{1.15}
\newcommand{\TestOursCRAGDiceMean}{83.43}
\newcommand{\TestOursCRAGDicePm}{1.32}
\newcommand{\TestOursCRAGHDMean}{198.9}
\newcommand{\TestOursCRAGHDPm}{17.6}
\newcommand{\TestDMaskMean}{\ensuremath{-}0.44}
\newcommand{\TestDMaskLo}{\ensuremath{-}1.33}
\newcommand{\TestDMaskHi}{+0.44}
\newcommand{\TestDMean}{+0.91}
\newcommand{\TestDLo}{+0.28}
\newcommand{\TestDHi}{+1.54}
\newcommand{\TestDMeanAbs}{0.91}
\newcommand{\TestDGlaSMean}{+0.51}
\newcommand{\TestDGlaSLo}{\ensuremath{-}0.52}
\newcommand{\TestDGlaSHi}{+1.54}
\newcommand{\TestDCRAGMean}{+1.31}
\newcommand{\TestDCRAGLo}{+0.56}
\newcommand{\TestDCRAGHi}{+2.07}
\newcommand{\TestDCRAGMeanAbs}{1.31}
\newcommand{\TestPos}{12}
\newcommand{\TestDEightMean}{+0.42}
\newcommand{\TestDEightLo}{\ensuremath{-}0.59}
\newcommand{\TestDEightHi}{+1.43}
\newcommand{\TestDEightGlaSMean}{+0.16}
\newcommand{\TestDEightGlaSLo}{\ensuremath{-}1.49}
\newcommand{\TestDEightGlaSHi}{+1.82}
\newcommand{\TestDEightCRAGMean}{+0.67}
\newcommand{\TestDEightCRAGLo}{\ensuremath{-}0.09}
\newcommand{\TestDEightCRAGHi}{+1.44}
\newcommand{\TestDNineMean}{+1.41}
\newcommand{\TestDNineLo}{+0.58}
\newcommand{\TestDNineHi}{+2.23}
\newcommand{\TestDNineMeanAbs}{1.41}
\newcommand{\TestDNineGlaSMean}{+0.86}
\newcommand{\TestDNineGlaSLo}{\ensuremath{-}0.77}
\newcommand{\TestDNineGlaSHi}{+2.48}
\newcommand{\TestDNineCRAGMean}{+1.95}
\newcommand{\TestDNineCRAGLo}{+0.63}
\newcommand{\TestDNineCRAGHi}{+3.28}
\newcommand{\CellDCRAGChosenRelMean}{+1.31}
\newcommand{\CellDCRAGReleasedRelMean}{+2.05}
\newcommand{\TestDDiceGlaSMean}{+0.95}
\newcommand{\TestDDiceGlaSLo}{\ensuremath{-}0.06}
\newcommand{\TestDDiceGlaSHi}{+1.95}
\newcommand{\TestDHDGlaSMean}{\ensuremath{-}6.2}
\newcommand{\TestDHDGlaSLo}{\ensuremath{-}12.5}
\newcommand{\TestDHDGlaSHi}{+0.2}
\newcommand{\TestDDiceCRAGMean}{+1.20}
\newcommand{\TestDDiceCRAGLo}{\ensuremath{-}0.15}
\newcommand{\TestDDiceCRAGHi}{+2.55}
\newcommand{\TestDHDCRAGMean}{\ensuremath{-}14.0}
\newcommand{\TestDHDCRAGLo}{\ensuremath{-}36.2}
\newcommand{\TestDHDCRAGHi}{+8.2}
\newcommand{\RValYZeroGlaS}{86.39}
\newcommand{\RValYZeroCRAG}{79.80}
\newcommand{\RValGOneGlaS}{87.09}
\newcommand{\RValGOneCRAG}{81.45}
\newcommand{\RValGTwoGlaS}{86.97}
\newcommand{\RValGTwoCRAG}{81.17}
\newcommand{\RValMOneGlaS}{87.12}
\newcommand{\RValMOneCRAG}{81.97}
\newcommand{\RValYZeroEGlaS}{86.41}
\newcommand{\RValYZeroECRAG}{80.68}
\newcommand{\RValGOneEGlaS}{87.05}
\newcommand{\RValGOneECRAG}{81.83}
\newcommand{\RValFTwoGlaS}{87.39}
\newcommand{\RValFTwoCRAG}{80.81}
\newcommand{\RValGThreeGlaS}{86.79}
\newcommand{\RValGThreeCRAG}{81.86}
\newcommand{\RAblPreMean}{+1.17}
\newcommand{\RAblPreLo}{+0.43}
\newcommand{\RAblPreHi}{+1.92}
\newcommand{\RAblUnmMean}{+0.98}
\newcommand{\RAblUnmLo}{\ensuremath{-}0.09}
\newcommand{\RAblUnmHi}{+2.04}
\newcommand{\RAblMaskMean}{+0.20}
\newcommand{\RAblMaskLo}{\ensuremath{-}0.75}
\newcommand{\RAblMaskHi}{+1.14}
\newcommand{\RAblSharedMean}{+0.28}
\newcommand{\RAblSharedLo}{\ensuremath{-}0.36}
\newcommand{\RAblSharedHi}{+0.91}
\newcommand{\RAblAuxINMean}{+0.56}
\newcommand{\RAblAuxINLo}{\ensuremath{-}1.36}
\newcommand{\RAblAuxINHi}{+2.48}
\newcommand{\RAblPreEMean}{+0.90}
\newcommand{\RAblPreELo}{\ensuremath{-}0.20}
\newcommand{\RAblPreEHi}{+1.99}
\newcommand{\RAblAuxPreMean}{\ensuremath{-}0.12}
\newcommand{\RAblAuxPreLo}{\ensuremath{-}1.48}
\newcommand{\RAblAuxPreHi}{+1.25}
\newcommand{\RValNSixteenGlaS}{86.81}
\newcommand{\RValNSixteenCRAG}{81.10}
\newcommand{\RValGOneSTwoGlaS}{87.16}
\newcommand{\RValGOneSTwoCRAG}{80.86}
\newcommand{\RValGOneSThreeGlaS}{86.57}
\newcommand{\RValGOneSThreeCRAG}{82.18}
\newcommand{\RAblStrideMean}{\ensuremath{-}0.31}
\newcommand{\RAblStrideLo}{\ensuremath{-}1.22}
\newcommand{\RAblStrideHi}{+0.60}
\newcommand{\RAblStrideINMean}{+0.87}
\newcommand{\RAblSeedTwoMean}{+0.47}
\newcommand{\RAblSeedTwoLo}{\ensuremath{-}1.09}
\newcommand{\RAblSeedTwoHi}{+2.02}
\newcommand{\RAblSeedThreeMean}{+0.83}
\newcommand{\RAblSeedThreeLo}{\ensuremath{-}1.09}
\newcommand{\RAblSeedThreeHi}{+2.75}
\newcommand{\RAblSeedGainMean}{0.73}
\newcommand{\RAblSeedGainMin}{0.47}
\newcommand{\RAblSeedGainMax}{0.90}
\newcommand{\RKQFourMean}{+0.98}
\newcommand{\RKQFourLo}{\ensuremath{-}0.09}
\newcommand{\RKQFourHi}{+2.06}
\newcommand{\RKQFourBaseGlaS}{87.78}
\newcommand{\RKQFourOursGlaS}{89.02}
\newcommand{\RKQFourBaseCRAG}{83.01}
\newcommand{\RKQFourOursCRAG}{83.74}
\newcommand{\RKRFSMean}{+2.30}
\newcommand{\RKRFSLo}{\ensuremath{-}3.77}
\newcommand{\RKRFSHi}{+8.36}
\newcommand{\RKRFSBaseGlaS}{78.20}
\newcommand{\RKRFSOursGlaS}{78.02}
\newcommand{\RKRFSBaseCRAG}{73.06}
\newcommand{\RKRFSOursCRAG}{77.83}
\newcommand{\TestDecEffOursMean}{+10.74}
\newcommand{\TestDecEffBaseMean}{+11.47}
\newcommand{\NDecOursAreaEffMean}{+9.28}
\newcommand{\NDecOursAreaEffLo}{+7.70}
\newcommand{\NDecOursAreaEffHi}{+10.85}
\newcommand{\NDecOursWSEffMean}{+1.12}
\newcommand{\NDecOursWSEffLo}{+0.75}
\newcommand{\NDecOursWSEffHi}{+1.50}
\newcommand{\ETwoBcpSGlaSF}{84.55}
\newcommand{\ETwoBcpSGlaSFPm}{2.40}
\newcommand{\ETwoBcpSGlaSDice}{83.82}
\newcommand{\ETwoBcpSGlaSDicePm}{1.96}
\newcommand{\ETwoBcpSGlaSHD}{85.43}
\newcommand{\ETwoBcpSGlaSHDPm}{8.82}
\newcommand{\ETwoBcpSCRAGF}{84.44}
\newcommand{\ETwoBcpSCRAGFPm}{1.18}
\newcommand{\ETwoBcpSCRAGDice}{86.39}
\newcommand{\ETwoBcpSCRAGDicePm}{1.09}
\newcommand{\ETwoBcpSCRAGHD}{159.25}
\newcommand{\ETwoBcpSCRAGHDPm}{13.08}
\newcommand{\ETwoGsGlaSF}{85.48}
\newcommand{\ETwoGsGlaSFPm}{0.78}
\newcommand{\ETwoGsGlaSDice}{84.43}
\newcommand{\ETwoGsGlaSDicePm}{1.16}
\newcommand{\ETwoGsGlaSHD}{81.04}
\newcommand{\ETwoGsGlaSHDPm}{5.72}
\newcommand{\ETwoGsCRAGF}{85.11}
\newcommand{\ETwoGsCRAGFPm}{1.17}
\newcommand{\ETwoGsCRAGDice}{86.51}
\newcommand{\ETwoGsCRAGDicePm}{1.53}
\newcommand{\ETwoGsCRAGHD}{160.94}
\newcommand{\ETwoGsCRAGHDPm}{20.14}
\newcommand{\ETwoDLo}{\ensuremath{-}0.20}
\newcommand{\ETwoDHi}{+1.79}
\newcommand{\ETwoDMeanAbs}{0.80}
\newcommand{\ConvGlaSBaseFifty}{66.5}
\newcommand{\ConvGlaSBaseTwoFifty}{71.7}
\newcommand{\ConvGlaSBaseFiveHundred}{76.8}
\newcommand{\ConvGlaSOursFifty}{67.4}
\newcommand{\ConvGlaSOursTwoFifty}{72.0}
\newcommand{\ConvGlaSOursFiveHundred}{78.3}
\newcommand{\ConvCRAGBaseFifty}{58.1}
\newcommand{\ConvCRAGBaseTwoFifty}{64.9}
\newcommand{\ConvCRAGBaseFiveHundred}{72.6}
\newcommand{\ConvCRAGOursFifty}{59.8}
\newcommand{\ConvCRAGOursTwoFifty}{63.7}
\newcommand{\ConvCRAGOursFiveHundred}{74.1}
\newcommand{\CBootGlaSCaseLo}{+0.07}
\newcommand{\CBootGlaSCaseHi}{+1.29}
\newcommand{\CBootGlaSCrossLo}{\ensuremath{-}0.57}
\newcommand{\CBootGlaSCrossHi}{+1.83}
\newcommand{\CBootCRAGCaseLo}{+0.64}
\newcommand{\CBootCRAGCaseHi}{+2.11}
\newcommand{\CBootCRAGCrossLo}{+0.29}
\newcommand{\CBootCRAGCrossHi}{+2.60}
\newcommand{\XBothDFMean}{+1.06}
\newcommand{\XBothDFLo}{\ensuremath{-}4.53}
\newcommand{\XBothDFHi}{+6.65}
\newcommand{\YJDVsINMean}{+0.58}
\newcommand{\YJDVsINLo}{\ensuremath{-}0.41}
\newcommand{\YJDVsINHi}{+1.58}
\newcommand{\YJDVsOursMean}{\ensuremath{-}0.16}
\newcommand{\YJDVsOursLo}{\ensuremath{-}1.18}
\newcommand{\YJDVsOursHi}{+0.85}
\newcommand{\YJDVsOursCRAGMean}{+0.32}
\newcommand{\YJDVsOursCRAGLo}{\ensuremath{-}0.84}
\newcommand{\YJDVsOursCRAGHi}{+1.49}
\newcommand{\PHGlaSF}{88.20}
\newcommand{\PHGlaSSec}{0.43}
\newcommand{\PHCRAGF}{83.29}
\newcommand{\PHCRAGSec}{2.61}
\newcommand{\PHTotalParams}{307.2}
\newcommand{\PHHeadParams}{3.81}
\newcommand{\PHHeadGMACs}{7.3}
\newcommand{\PHTotalGMACs}{275.3}
\newcommand{\PHDVsOursMeanAbs}{0.99}
\newcommand{\PHDVsBaseMeanAbs}{1.41}
\newcommand{\RegFOneDistillAbs}{2.07}
\newcommand{\ParamRatio}{10.6}
\newcommand{\MacPerPixelRatio}{12.5}
\newcommand{\PHAdvBaseLo}{+0.09}
\newcommand{\PHAdvBaseHi}{+2.73}
\newcommand{\PHAdvOursLo}{\ensuremath{-}0.44}
\newcommand{\PHAdvOursHi}{+2.43}
\newcommand{\ProbeGlaSGapPhikon}{0.5}
\newcommand{\ProbeCRAGGapPhikon}{1.6}
\newcommand{\MOneVsINMean}{+1.45}
\newcommand{\MOneVsINLo}{+0.57}
\newcommand{\MOneVsINHi}{+2.33}
\newcommand{\MOneVsINCRAGMean}{+2.17}
\newcommand{\MOneVsINCRAGLo}{+1.03}
\newcommand{\MOneVsINCRAGHi}{+3.30}
\newcommand{\ErrFPD}{\ensuremath{-}4.19}
\newcommand{\ErrFPLo}{\ensuremath{-}11.33}
\newcommand{\ErrFPHi}{+2.96}
\newcommand{\ErrFNBase}{109.2}
\newcommand{\ErrFNOurs}{99.8}
\newcommand{\ErrFND}{\ensuremath{-}9.38}
\newcommand{\ErrFNLo}{\ensuremath{-}18.34}
\newcommand{\ErrFNHi}{\ensuremath{-}0.41}
\newcommand{\ErrFNPct}{9}
\newcommand{\ErrMergeBase}{45.5}
\newcommand{\ErrMergeOurs}{41.8}
\newcommand{\ErrMergeD}{\ensuremath{-}3.69}
\newcommand{\ErrMergeLo}{\ensuremath{-}6.95}
\newcommand{\ErrMergeHi}{\ensuremath{-}0.43}
\newcommand{\ErrSplitD}{+0.88}
\newcommand{\ErrSplitLo}{\ensuremath{-}1.28}
\newcommand{\ErrSplitHi}{+3.03}
\newcommand{\RRCRAGMedBase}{80.9}
\newcommand{\RRCRAGMedOurs}{83.4}
\newcommand{\RRCRAGMedDelta}{+2.49}
\newcommand{\RRCRAGMedLo}{+0.51}
\newcommand{\RRCRAGMedHi}{+4.48}
\newcommand{\OpBaseRelF}{67.77}
\newcommand{\OpBaseAreaF}{78.22}
\newcommand{\OpBaseWSF}{79.80}
\newcommand{\OpOursRelF}{71.05}
\newcommand{\OpOursRelFP}{3{,}269}
\newcommand{\OpOursRelFN}{1{,}533}
\newcommand{\OpOursAreaF}{80.32}
\newcommand{\OpOursAreaFP}{958}
\newcommand{\OpOursAreaFN}{1{,}784}
\newcommand{\OpOursWSF}{81.45}
\newcommand{\OpOursWSFP}{1{,}040}
\newcommand{\OpOursWSFN}{1{,}597}
\newcommand{\TertGlaSA}{7{,}193}
\newcommand{\TertGlaSB}{16{,}053}
\newcommand{\TertCRAGA}{13{,}888}
\newcommand{\TertCRAGB}{40{,}060}
\newcommand{\XCtoGBase}{57.24}
\newcommand{\XCtoGOurs}{58.40}
\newcommand{\XCtoGD}{+1.16}
\newcommand{\XCtoGLo}{\ensuremath{-}5.84}
\newcommand{\XCtoGHi}{+8.17}
\newcommand{\XGtoCBase}{50.59}
\newcommand{\XGtoCOurs}{51.54}
\newcommand{\XGtoCD}{+0.96}
\newcommand{\XGtoCLo}{\ensuremath{-}4.55}
\newcommand{\XGtoCHi}{+6.46}
\newcommand{\ETwoFourBaseGlaS}{85.86}
\newcommand{\ETwoFourOursGlaS}{85.88}
\newcommand{\ETwoFourBaseCRAG}{83.86}
\newcommand{\ETwoFourOursCRAG}{84.94}

\newcommand{\ci}[2]{[#1, #2]}
\newcommand{\Method}{PathoPrime}

\begin{document}

\let\WriteBookmarks\relax

\shorttitle{}
\shortauthors{Zahid et~al.}

\title [mode = title]{PathoPrime: Priming a compact encoder with pathology features for semi-supervised colorectal gland instance segmentation}                      



\author[1]{Zahid Ullah}[orcid=0000-0002-0184-7620]

\author[2]{Saeed Ahmad}[orcid=0000-0002-6164-8578]

\author[1]{Jihie Kim}[orcid=0000-0003-2358-4021]
\cormark[1]
\ead{jihie.kim@dgu.edu}
\credit{Formal analysis, Investigation, Supervision, Project administration, Project management.}

\affiliation[1]{organization={Department of Computer Science and Artificial Intelligence},
                addressline={Dongguk University},
                city={Seoul},
                postcode={04620},
                country={Republic of Korea}}

\affiliation[2]{organization={IKLab Inc.},
city={Seoul},
postcode={08506},
country={Republic of Korea}}

\cortext[cor1]{Corresponding author}

\begin{abstract}
Gland instance segmentation in haematoxylin and eosin (H\&E) histology makes the architecture of colorectal adenocarcinoma measurable, but annotating every gland is slow, and semi-supervised segmenters still initialise their encoders with natural-image (ImageNet) weights. Pathology foundation models offer richer tissue representations, but using them as backbones or as training-time teachers adds a large network at inference or at every training step. We propose \Method{}, a label-free method that transfers the knowledge of a frozen pathology foundation model into the encoder of a compact semi-supervised segmenter once, before segmentation training. A ResNet34 encoder learns to predict frozen Phikon-v2 features of unlabelled tissue crops from block-masked views at its two deepest stages. The primed encoder initialises an unchanged semi-supervised learner, so the deployed context-encoder network (CE-Net) keeps its original size and inference cost. On the public GlaS and CRAG datasets, priming raised the gland-interior intersection over union (IoU) of a linear probe on the frozen encoder from \ProbeCRAGIN\% to \ProbeCRAGOurs\% on CRAG before any annotation was used. With one eighth of the images labelled, it improved the test object-level F1 score of bidirectional copy-paste (BCP) by \TestDMeanAbs{} points over 16 paired runs (95\% confidence interval 0.28 to 1.54), with the gain concentrated on CRAG (\TestDCRAGMeanAbs{} points; 0.56 to 2.07) and not significant on GlaS. Priming also improved other semi-supervised learners and stabilised their training. Training-dynamics and error analyses suggest that the benefit acts mainly through cleaner early pseudo-labels, and instance post-processing affected benchmark results far more than initialisation.
\end{abstract}



\maketitle

\section{Introduction}
\label{intro}

Colorectal cancer is among the most frequently diagnosed cancers and one of the leading causes of cancer death worldwide \citep{bray2024global}, and its histological assessment still rests, to a large extent, on how glands look. Well-differentiated adenocarcinomas preserve regular tubular glands with clear lumens; as differentiation is lost, glands fuse, branch, crowd together and eventually stop forming recognisable structures at all \citep{fleming2012colorectal,nagtegaal20192019}. Grading schemes turn this continuum into categories largely through the proportion of tumour that still forms glands \citep{nagtegaal20192019}, and the architectural features that pathologists weigh by eye (gland number, size, shape and separation) are exactly the quantities that an instance segmentation of an H\&E image would make measurable \citep{sirinukunwattana2017gland,graham2019mild}. Gland instance segmentation is therefore not an end in itself. It is the step that would let computational pathology measure glandular architecture rather than estimate it.

\begin{figure*}[!tp]
\centering
\includegraphics[width=\textwidth]{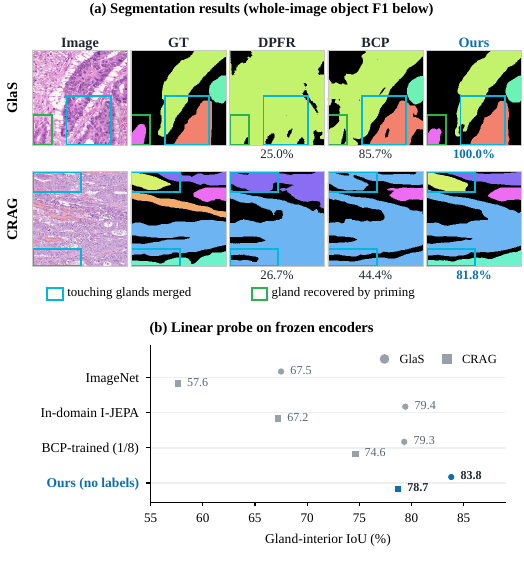}
\caption{\Method{} improves gland separation without changing the deployed model. (a)~GlaS and CRAG test crops with one eighth of the images labelled; predictions are coloured by their matched reference gland. (b)~Gland-interior IoU of linear probes on frozen ResNet34 encoders.}
\label{fig:teaser}
\end{figure*}

Ideally, a gland segmenter would be trained on enough expertly delineated glands to cover the morphological range it will meet in practice, from regular benign crypts to the fused and cribriform structures of high-grade tumours, and it would be cheap enough to run over every field of view of every slide. Neither condition holds easily. Instance annotation is slow precisely where it matters most: touching glands must be pulled apart one boundary at a time, and irregular malignant glands have no obvious template to trace. The two public benchmarks that most studies rely on, GlaS \citep{sirinukunwattana2017gland} and CRAG \citep{graham2019mild}, contain 258 training images between them, and new cohorts rarely arrive with annotations of any kind. Fully supervised architectures designed for this task, from contour-aware networks \citep{chen2017dcan} and minimal-information-loss dilated networks \citep{graham2019mild} to full-resolution networks \citep{qu2019fullnet}, segmentation--emendation models \citep{xie2019deep} and CE-Net \citep{gu2019net}, show what is possible with dense labels. They say little about what happens when only a handful of images have been traced.

Semi-supervised segmentation is the obvious response, and the field has explored it thoroughly. Mean-teacher methods \citep{tarvainen2017mean} generate pseudo-labels from an exponential moving average (EMA) of the student; uncertainty-based methods \citep{luo2021urpc,chen2024evidence} decide how much those pseudo-labels should be trusted; bidirectional copy-paste (BCP) \citep{bai2023bcp} mixes annotated and pseudo-labelled regions inside one training crop; and gland-specific methods add contrastive consistency, label-error correction and density-guided feature perturbation \citep{yu2025semi,wang2024incomplete,yu2026dpfr}. What these methods share is easy to overlook. Each changes \emph{how supervision reaches the network}: which pixels are trusted, how views are perturbed, how labelled and unlabelled crops are combined. Almost none of them changes \emph{where the network starts}. The compact CE-Net models that dominate semi-supervised gland segmentation begin from ImageNet weights, that is, from features learned to tell dogs from cars in natural photographs. With nine or eighteen annotated images, the pseudo-labels on which the whole semi-supervised phase depends are produced, at least early on, by an encoder that has never seen tissue. One would expect this to matter most for the hard cases, such as stroma that resembles glandular epithelium or neighbouring glands separated by a thin band of tissue, and these are also the errors that most affect instance-level metrics.

A different line of work has, in the meantime, produced exactly the kind of tissue representation that these segmenters lack. Pathology foundation models such as UNI \citep{chen2024towards}, Prov-GigaPath \citep{xu2024whole} and Phikon-v2 \citep{filiot2024phikonv2} are vision transformers trained on hundreds of millions of histology tiles, and their spatial features encode stain, cell type and tissue architecture in ways that ImageNet features do not. Earlier evidence that in-domain pretraining helps histology tasks, from contrastive pretraining for slide-level prediction \citep{schirris2022deepsmile} to self-supervised convolutional encoders \citep{ciga2022self,kang2023benchmarking} and direct comparisons for gland and cell segmentation \citep{kataria2023pretrain}, makes it reasonable to expect that these models would help gland segmentation too. The difficulty lies in how they are brought in. Used as the segmentation backbone \citep{thai2026unisemalign,horst2024cellvit} or as a prompted segmenter \citep{zhang2024glandsam}, a foundation model keeps a network of 300 million parameters or more in every inference pass. Used as a teacher during task training \citep{huang2025learnable,lv2026computationally,lu2025uncol}, it runs at every step of every training run, a cost that multiplies quickly once one accounts for repeated label subsets, seeds and ablations. General-purpose distillation into smaller pathology encoders \citep{filiot2025distilling,grashei2026pathryoshka} reduces the size of the network, but the result is still a transformer that is not the encoder of the gland segmenter, and it is trained without regard to the feature stages that the segmenter actually uses. \cref{tab:gap} summarises where representative recent methods bring knowledge into semi-supervised segmentation.

The consequence is a choice that should not have to be made. Practitioners who need a compact, deployable segmenter fall back to ImageNet initialisation and forgo pathology knowledge; those who want that knowledge accept a large network at inference or a large teacher in every training loop. Indirectly, the field has also learned little about the starting representation itself. Because initialisation is rarely varied in semi-supervised gland segmentation, we do not know how much of the difficulty of learning from nine annotated images is a problem of supervision and how much is a problem of representation, nor whether a better starting point survives the hundreds of epochs of pseudo-labelling that follow. The latter question is not trivial. Gains from pretraining can shrink or disappear with long training schedules \citep{he2019rethinking}, ImageNet transfer to medical images helps compact models less than one might assume \citep{raghu2019transfusion}, and effects of initialisation are often of the same order as the variation between training runs \citep{bouthillier2021accounting}.

This paper asks whether the knowledge of a pathology foundation model can be transferred \emph{once}, before the first segmentation update, into the compact encoder that a semi-supervised gland segmenter will deploy, and whether that transfer changes which glands the final model detects. The conceptual model behind the question is simple. If the encoder already separates gland interiors from stroma and lumen before training begins, the early pseudo-labels should be cleaner, the semi-supervised phase should build on them, and the instance post-processing, which separates touching glands using the predicted interior probability, should receive maps in which neighbouring glands are easier to tell apart. Each link of this chain can be tested: the representation before training, the training dynamics, and the instance errors after it.

We introduce \Method{}, a label-free pretraining method for the encoder of a semi-supervised gland segmenter. Its objective is inherited from masked feature prediction. MaskDistill \citep{peng2022unified} showed that a student can learn by predicting the features of a frozen pretrained model at hidden image locations, and joint-embedding predictive architectures \citep{assran2023ijepa,bardes2024revisiting} likewise predict the representations of hidden regions from their visible context. \Method{} brings this objective to histology and to the encoder that the gland segmenter will actually use. A frozen Phikon-v2 encodes an intact tissue crop, and an ImageNet-initialised ResNet34 predicts its features from a block-masked view of the same crop. The teacher's native token grid supervises the stride-16 stage of the encoder, and pooled tokens supervise the stride-32 stage that feeds the CE-Net bottleneck. No annotation is read at this stage, and only the encoder weights are carried forward into semi-supervised training. The foundation model is then discarded, so semi-supervised training and inference cost exactly what they cost with ImageNet initialisation.

Because the transferred features must remain useful after the encoder has been trained to distinguish and separate individual glands, we follow the transfer from representation to individual glands (\cref{fig:teaser}). Before segmentation training, a supervised linear probe on the frozen encoder measures how readily its features identify gland interiors. After segmentation training, paired runs that share annotated images, schedule, checkpoint selection and post-processing isolate the effect of the initial weights on the detected glands, and a decomposition of instance errors under fixed post-processing shows which errors change. Specifically, the study tests three things: whether priming makes gland interiors more accessible in the frozen encoder than ImageNet initialisation does; whether a primed encoder improves instance-level detection after semi-supervised training, with the deployed network unchanged; and whether any improvement holds across semi-supervised learners, post-processing rules and datasets, or depends on a particular combination of them. We report where the answer is positive and where the evidence does not yet allow a firm conclusion.

The study matters on two levels. Practically, it offers a way to use a pathology foundation model in gland segmentation without paying for it at deployment: the one-off pretraining takes about 1.5\,h per dataset on a single GPU, and the segmenter that results has the size and speed of the original CE-Net, which is what a laboratory processing whole slides would actually run. Scientifically, it isolates a design choice that semi-supervised gland segmentation has largely left fixed, and it measures, with paired runs and explicit uncertainty, how much of a better starting representation survives semi-supervised training and in which errors it shows up. The main contributions of this work are summarised as follows:
\begin{itemize}
\item We propose \Method{}, a label-free method that primes the compact encoder of a semi-supervised gland segmenter with pathology foundation-model knowledge before segmentation training begins.
\item We design a multi-scale masked feature prediction objective that aligns the two deepest encoder stages with spatial features of a frozen pathology foundation model; the teacher is discarded after pretraining, so the deployed segmenter keeps its original size and inference cost.
\item We show that priming makes gland interiors more linearly accessible in the frozen encoder and, on crowded CRAG tissue, reduces missed and merged glands after semi-supervised training.
\item Extensive experiments on GlaS and CRAG show that \Method{} improves several semi-supervised learners as a drop-in initialisation, with the clearest gains on CRAG.
\end{itemize}


\section{Related work}
\label{sec:related}

Work relevant to \Method{} sits at the meeting point of three literatures that have, until recently, developed more or less independently: gland instance segmentation in histopathology, semi-supervised medical image segmentation, and large-scale representation learning, both in pathology and in general computer vision. The question that connects them, and the one that organises this review, is where prior knowledge enters a segmentation model trained with few labels. It can enter through the \emph{supervision}, by deciding how unlabelled pixels are used; through the \emph{representation}, by deciding which features the encoder starts from; or through the \emph{deployed network}, by keeping a large pretrained model at inference. Most of the literature has worked on the first route, and a growing part on the third. The second, which is the one \Method{} takes, has received far less attention, and the reasons for that, as well as the evidence for and against it, are what we examine below. \cref{tab:gap} summarises this landscape for representative recent methods.

\begin{table*}[!t]
\centering
\caption{Representative recent semi-supervised segmentation methods and where pathology knowledge enters training.}
\label{tab:gap}
\setlength{\tabcolsep}{4pt}
\footnotesize
\begin{tabular}{@{}>{\raggedright\arraybackslash}p{0.15\textwidth}>{\raggedright\arraybackslash}p{0.09\textwidth}>{\raggedright\arraybackslash}p{0.29\textwidth}>{\raggedright\arraybackslash}p{0.17\textwidth}>{\raggedright\arraybackslash}p{0.23\textwidth}@{}}
\toprule
Method & Venue (year) & Strategy & Foundation model & Limitation\\
\midrule
BCP \citep{bai2023bcp} & CVPR (2023) & Bidirectional copy-paste of labelled and unlabelled crops in a mean teacher & None & Encoder starts from natural-image (ImageNet) features\\
DCCL-Seg \citep{yu2025semi} & IEEE JBHI (2025) & Feature-enhanced contrastive learning with dual consistency for glands & None & ImageNet start; additional training-time modules\\
DPFR \citep{yu2026dpfr} & MedIA (2026) & Density-guided feature perturbation and feature recalibration & None & ImageNet start; additional training-time modules\\
SemiSAM+ \citep{zhang2025semisam+} & MedIA (2025) & Frozen promptable foundation models provide pseudo-labels to a task-specific segmenter & General-purpose (SAM), throughout training & Foundation model runs at every training step; not pathology-specific\\
KnowSAM \citep{huang2025learnable} & IEEE TMI (2025) & SAM predictions distilled into the semi-supervised sub-networks & SAM, throughout training & Training-time cost at every step\\
UniSemAlign \citep{thai2026unisemalign} & arXiv (2026) & Pathology foundation encoder as the backbone of a semi-supervised segmenter & Pathology model, as the deployed backbone & Large network kept at inference\\
\midrule
\textbf{\Method{} (ours)} & -- & Label-free priming of the compact encoder before semi-supervised training & Pathology model, during pretraining only & Deployed CE-Net unchanged\\
\bottomrule
\end{tabular}
\end{table*}

\subsection{Gland instance segmentation and the difficulty of evaluating it}
\label{sec:related_gland}

Gland segmentation became a benchmark problem with the GlaS challenge \citep{sirinukunwattana2017gland}, which also fixed the object-level metrics (object F1, object Dice and object Hausdorff distance) that the field still reports. The challenge made one thing clear early on: segmenting glandular tissue is not the hard part. The hard part is separating glands that touch and counting every one of them, especially in malignant tissue, where lumens collapse and epithelium from neighbouring glands fuses. The methods that did well addressed this explicitly. DCAN \citep{chen2017dcan} predicted gland objects and their contours in two branches and combined them at inference, an idea that, in one form or another, almost every later method has kept. MILD-Net \citep{graham2019mild} argued that repeated down-sampling destroys the boundary information needed to split adjacent glands and reinjected the original image at several depths; it also introduced CRAG, a larger and more heterogeneous colorectal cohort. Full-resolution networks \citep{qu2019fullnet} pushed the same argument further by avoiding down-sampling altogether, and the segmentation--emendation model of \citet{xie2019deep} treated instance errors as something a second network could learn to correct. CE-Net \citep{gu2019net}, originally proposed for general 2D medical segmentation, combines a ResNet encoder with dense atrous convolution and residual multi-kernel pooling, and it has since become the default backbone in semi-supervised gland work, largely because recent methods have adopted it to remain comparable with one another.

Two observations about this body of work matter for what follows. First, nearly all of it separates instances through a dense intermediate output (a contour map, an interior probability, or, for nuclei, the horizontal and vertical distance maps of HoVer-Net \citep{graham2019hover}) followed by hand-designed post-processing such as marker-controlled watershed. The quality of an instance segmentation therefore depends both on the network and on decisions made after it, and these decisions are often under-reported. Second, the GlaS object metrics are lenient in a specific way. A prediction counts as a true positive if it covers half of a reference gland, so a merged pair of glands can still score one correct detection. Metrics that penalise merges and splits more directly, such as the aggregated Jaccard index \citep{kumar2017dataset} and panoptic quality \citep{kirillov2019panoptic}, are standard for nuclei but rarely reported for glands, and Metrics Reloaded \citep{maier2024metrics} argues, persuasively in our view, that the choice of metric should follow properties of the task such as whether objects touch. Taken together, the consequence is uncomfortable. The published numbers on GlaS and CRAG mix the contribution of the model with that of post-processing and evaluation code, and comparisons across papers are less informative than the tables suggest. Below, we discuss this issue because it bears directly on how semi-supervised gland methods have been compared.

\subsection{Semi-supervised segmentation: improving the supervision}
\label{sec:related_ssl}

Semi-supervised segmentation exploits unannotated images through consistency regularisation, pseudo-labelling or, most often, both. The mean teacher \citep{tarvainen2017mean} enforces agreement between a student and an exponential moving average (EMA) of its own weights, which gives smoother targets than the student alone; FixMatch \citep{sohn2020fixmatch} and UniMatch \citep{yang2023unimatch} train on strongly perturbed views with confident pseudo-labels from weakly perturbed ones. Medical extensions have mostly tried to make the pseudo-labels more trustworthy. MC-Net+ \citep{wu2022mcnetplus} uses disagreement between slightly different decoders to concentrate learning on ambiguous regions, CMMT-Net \citep{li2024diversity} combines cross-head mutual mean teaching with several kinds of perturbation, and \citet{zeng2024consistency} feed decoder discrepancy back to the encoder. Uncertainty rectification \citep{luo2021urpc}, evidential uncertainty \citep{chen2024evidence}, adversarial shape constraints \citep{wang2023cat} and attention distillation \citep{zhong2023semi,zhong2024semi} pursue the same aim from different angles, and contrastive or prototype-level objectives \citep{you2022simcvd,chaitanya2023local,wu2025dual} supervise the features rather than the outputs. Bidirectional copy-paste (BCP) \citep{bai2023bcp} takes a simpler route: it pastes labelled and unlabelled crops into each other so that the two share an empirical distribution, and despite its simplicity it remains one of the strongest general-purpose baselines.

Much of this work was designed and validated on volumetric organ segmentation, such as the left atrium, pancreas or cardiac structures in MRI and CT, and URPC was introduced for the gross tumour volume of nasopharyngeal carcinoma \citep{luo2021urpc}. In these settings the target is usually a single connected structure with a fairly stable shape. Glands are almost the opposite: many small instances per image, variable shapes, and boundaries that matter more than interiors. It is not obvious that mechanisms tuned for organ masks transfer, and gland-specific methods have accordingly added task-aware components. ILECGJL corrects incomplete and noisy labels \citep{wang2024incomplete}; DCCL-Seg adds signed-distance contrastive learning and dual consistency \citep{yu2025semi}; DPFR perturbs features according to gland density and recalibrates them \citep{yu2026dpfr}; Semi-MoE combines experts for segmentation, signed distance and boundaries \citep{vu2025semimoe}; and \citet{pham2025csds} separate stain from structure in two students. Each of these methods reports gains over generic semi-supervised baselines, and the direction of progress is consistent: in the comparison compiled by \citet{yu2026dpfr}, object F1 on CRAG with one eighth of the images labelled rises from 63.0\% for supervised-only training through 72.0\% for BCP and 76.9\% for CDMA+ to 80.4\% for DPFR, against 89.5\% with full supervision.

There are, however, two reasons to read these gains with some caution. The first is that, as noted above, the reported numbers depend on training schedules, checkpoint selection and post-processing that differ between papers and are not always released. Our own re-training of supervised-only CE-Net and BCP under a shared pipeline (\cref{sec:sota}) produced CRAG scores well above those reported in \citet{yu2026dpfr}, which suggests that pipeline choices can move results by more than the differences between methods. The second, and the more relevant here, is what these methods leave untouched. Every one of them changes how supervision reaches the network, yet every one of them starts the encoder from ImageNet weights. With nine or eighteen annotated images, the pseudo-labels that drive the whole semi-supervised phase come from an encoder that has never been trained on tissue, and the literature has not asked how much of the remaining gap to full supervision is a gap in supervision and how much a gap in representation.

A smaller and more recent set of methods brings foundation models into the semi-supervised loop. SemiSAM+ \citep{zhang2025semisam+} lets a task-specific segmenter prompt frozen promptable models for pseudo-labels, and KnowSAM \citep{huang2025learnable} distils the predictions of SAM \citep{kirillov2023sam} into semi-supervised sub-networks. Both show that external knowledge can improve pseudo-labels. Both also run a large model at every training step, and both rely on general-purpose segmentation models whose training data contain little or no histology. GlandSAM \citep{zhang2024glandsam} adapts SAM to glands by injecting morphological priors and dispenses with labels entirely, but keeps a SAM-scale network at inference. These methods answer the question of whether foundation-model knowledge helps; they do not answer whether it can be obtained without paying for the foundation model throughout training and deployment.

\subsection{Pathology representations: from in-domain pretraining to foundation models}
\label{sec:related_fm}

The case for starting from tissue rather than from natural images predates foundation models. \citet{ciga2022self} trained SimCLR on dozens of unlabelled histology datasets and found that the resulting compact encoders outperformed ImageNet weights on classification, segmentation and regression, with the diversity of the pretraining data mattering more than its sheer size. \citet{kang2023benchmarking} reached a similar conclusion across several self-supervised methods and released ResNet-50 and ViT-S encoders pretrained on TCGA, and \citet{schirris2022deepsmile} showed the benefit for slide-level prediction. The evidence for dense prediction is thinner and less uniform. \citet{kataria2023pretrain}, who compared histopathology-specific and ImageNet weights specifically for gland and cell segmentation, found that the advantage of in-domain pretraining depended on the task, the amount of training data and whether the test data were in distribution, which is a useful corrective to the assumption that in-domain features are always better.

Pathology foundation models have since scaled in-domain pretraining by two or three orders of magnitude. UNI \citep{chen2024towards} and Phikon-v2 \citep{filiot2024phikonv2} are ViT-L models trained with DINOv2-style self-distillation \citep{oquab2023dinov2} on hundreds of millions of tiles; Virchow \citep{vorontsov2024foundation} targets pan-cancer detection; Prov-GigaPath \citep{xu2024whole} adds a slide-level encoder; CONCH \citep{lu2024visual} aligns images with text; and PathoDuet \citep{hua2024pathoduet} models relations across magnifications and stains. Their evaluations, however, have concentrated on tile classification, slide-level prediction and retrieval, typically with linear probes or light heads. Dense instance segmentation has received comparatively little scrutiny, and where foundation encoders have been used for it, as in CellViT \citep{horst2024cellvit} for nuclei or UniSemAlign \citep{thai2026unisemalign} for semi-supervised histopathology segmentation, the foundation model becomes the backbone of the deployed network. That choice is defensible when accuracy is the only concern. It is harder to defend for gland segmentation at the scale of whole slides, where a ViT-L backbone multiplies the cost of every tile, and it leaves untested whether the knowledge in these models could reach a compact segmenter by another route.

Better features do not remove domain shift either. Stain and scanner variation remains one of the main reasons histology models fail on new laboratories, and colour augmentation and stain normalisation change how robust convolutional networks are to it \citep{tellez2019quantifying}. Foundation models trained on many sites are expected to be more robust, but whether that robustness survives transfer into a compact encoder, and then fine-tuning on a single small cohort, is an open question that none of the studies above addresses.

\subsection{Masked prediction and distillation from frozen teachers}
\label{sec:related_mim}

If a foundation model is to be used only as a source of training signal, the objective that transfers its knowledge matters. Masked image modelling learns by predicting the content of hidden regions, whether pixels \citep{he2022mae} or hand-crafted descriptors such as HOG \citep{wei2022maskfeat}. Joint-embedding predictive architectures \citep{assran2023ijepa,bardes2024revisiting} predict representations instead of pixels, using an EMA of the context encoder as the target, on the argument that pixel-level targets waste capacity on low-level detail. For histology, where colour and texture vary strongly with staining, the argument has some intuitive force: a pixel target asks the encoder to reproduce stain, which is precisely what a segmenter should learn to ignore.

A second line of work replaces the EMA target with a frozen pretrained model. Feature distillation \citep{wei2022contrastive} regresses the normalised features of a pretrained encoder such as CLIP or DINO and reports that this alone improves fine-tuning; BEiT v2 \citep{peng2022beit} predicts discrete tokens distilled from CLIP features at masked positions; MILAN \citep{hou2022milan} predicts CLIP features directly; and MaskDistill \citep{peng2022unified} unifies these approaches as predicting the normalised features of a frozen teacher at masked positions. TinyMIM \citep{ren2023tinymim} studies how to distil large masked-image models into small vision transformers and finds that the choice of target (features, attention or token relations) matters more than one might expect. Masked generative distillation \citep{yang2022masked} applies a related idea during task training, asking masked student features to reconstruct the full teacher features for detection and segmentation.

Two things stand out when these studies are read together. One is that the role of masking is not settled. MaskDistill and MILAN mask the student input, whereas feature distillation reaches strong results without masking at all, so whether masking adds anything beyond the choice of teacher appears to depend on the setting, and we treat it as an empirical question rather than an assumption (\cref{sec:ablation}). The other is a matter of scope. All of these methods pretrain vision transformers on natural images and transfer between models of the same family, and they evaluate the result by fine-tuning on classification, detection or semantic segmentation benchmarks. Transfer from a pathology vision transformer into a convolutional encoder, aligned with the feature stages a gland segmenter actually uses, and evaluated by what happens to individual glands after semi-supervised training, lies outside what they examined.

\subsection{Knowledge transfer and the role of initialisation}
\label{sec:related_kd}

Knowledge distillation transfers the outputs \citep{hinton2015distilling} or intermediate features \citep{yang2022masked} of a large teacher to a compact student, and medical segmentation has adopted it in several forms. Foundation models are used as backbones \citep{thai2026unisemalign}, adapted through prompts \citep{zhang2024glandsam,ma2024segment,kirillov2023sam}, or distilled during task training \citep{huang2025learnable,lv2026computationally}. UnCoL \citep{lu2025uncol} distils a frozen medical foundation model into a compact student throughout labelled pretraining and semi-supervised training, and TS-KD \citep{liang2025tskd} pretrains a compact student on synthetic images using a teacher that has first been fine-tuned with labels. In pathology specifically, foundation models have been compressed into smaller general-purpose encoders \citep{filiot2025distilling,grashei2026pathryoshka}. These studies establish that a compact model can inherit much of a large model's behaviour. They differ from \Method{} in where and when the transfer happens: either the teacher stays in the training loop, or it is first adapted with labels, or the student is itself a general-purpose transformer that is not the encoder of the segmenter being deployed.

\citet{he2019rethinking} showed that, with a long enough schedule, randomly initialised detectors can match ImageNet-pretrained ones, with pretraining mainly accelerating convergence. \citet{raghu2019transfusion} found that ImageNet transfer brings limited benefit to compact models on medical images, and that part of what does transfer reflects the scale of the pretrained weights rather than the features themselves. \citet{li2018adaptive} showed that re-estimating batch-normalisation statistics on target-domain data can recover a substantial part of the gain from domain adaptation, which means that any pretraining on target tissue may help partly for this reason alone. And \citet{bouthillier2021accounting} documented that the variance from data splits and random seeds is frequently as large as the differences reported between methods. These results are, in a sense, a warning to studies like ours. They predict that the benefit of a better initialisation may shrink under long semi-supervised schedules, that some of it may come from low-level adaptation rather than semantic knowledge, and that a single-run comparison could not tell either way.

\subsection{Synthesis and the gap this study addresses}
\label{sec:related_gap}

The literature has made steady progress on one route into a label-efficient gland segmenter and left the other two in an unsatisfactory state. Supervision has been refined extensively, with each generation of semi-supervised methods extracting more from unlabelled tissue, but always starting from the same ImageNet encoder and evaluated under pipelines that are hard to compare. Pathology knowledge, meanwhile, has become abundant in foundation models, but it has reached segmentation almost only by keeping those models in the network at inference or in the training loop. Between these two lines sits a question that, to our knowledge, has not been asked directly: can the knowledge of a pathology foundation model be placed in the compact encoder \emph{before} semi-supervised training begins, so that the deployed network and the semi-supervised method stay exactly as they are? The general vision literature on masked distillation suggests a mechanism for doing so, and the literature on initialisation explains why the answer cannot be taken for granted.

 \Method{} occupies the empty cell. It uses a pathology foundation model only as a frozen source of targets in a single label-free pretraining stage, it transfers those targets into the two deepest stages of the convolutional encoder that the gland segmenter deploys, and it leaves the semi-supervised objective, the network and the inference cost unchanged. Because the initialisation literature gives good reasons for scepticism, the study is designed to test rather than assume the benefit. Every primed run is paired with an ImageNet-initialised run that shares its annotated subset, schedule and post-processing; the effect is followed from the frozen representation through training dynamics to individual instance errors; the same encoder is applied to several semi-supervised learners; and two controls address the most obvious alternative explanations, namely in-domain pretraining without a foundation model (I-JEPA on the same tissue) and keeping the foundation model in the training loop as an auxiliary teacher. Where the evidence supports a gain, and where it does not, is reported in \cref{sec:paired,sec:sota,sec:postproc}.

\section{Methodology}

\subsection{Overview}
\begin{figure*}[!tbp]
\centering\includegraphics[width=\textwidth]{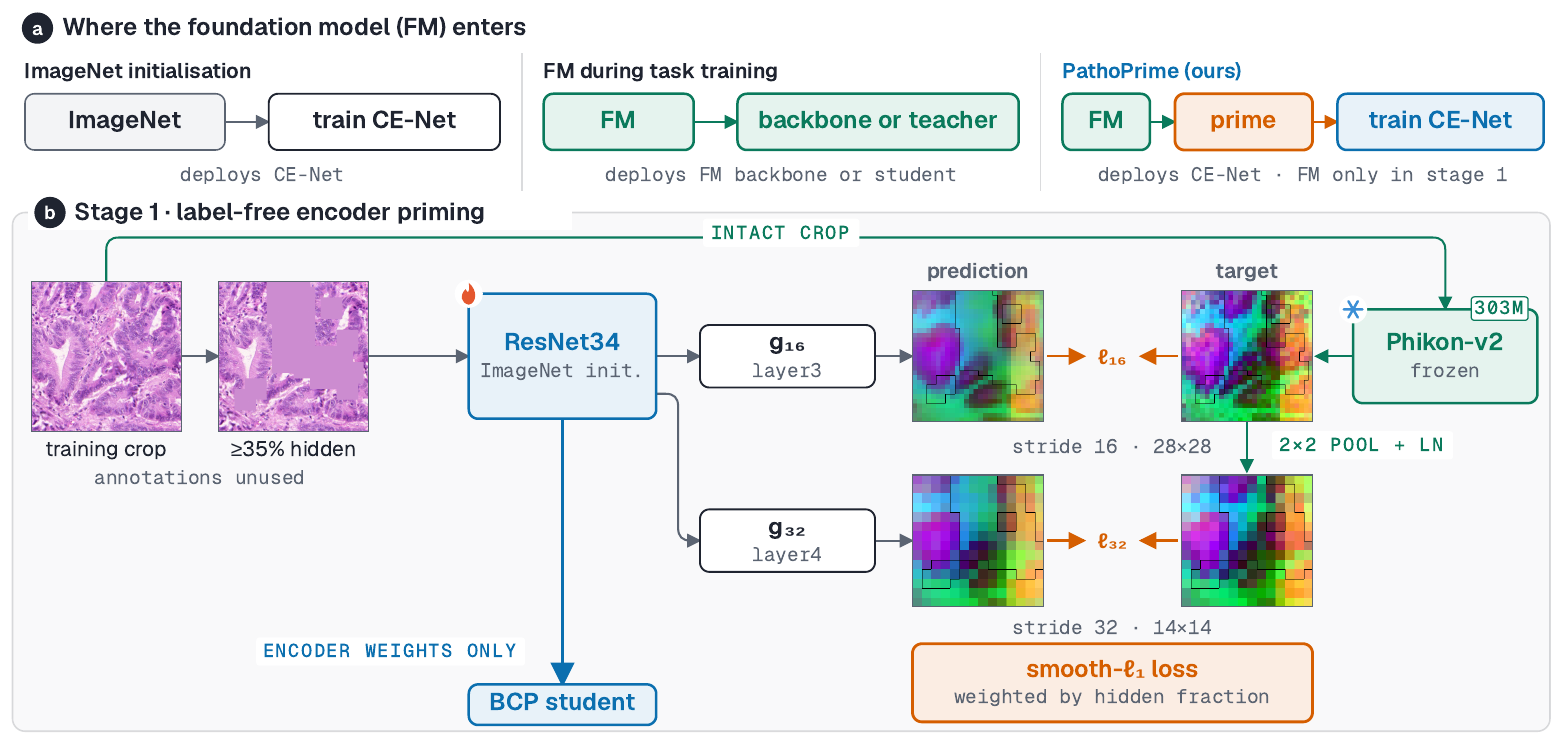}
\caption{Overview of \Method{}. (a)~Where a foundation model (FM) enters semi-supervised gland segmentation. (b)~Stage~1: a block-masked crop predicts two scales of frozen Phikon-v2 features (PCA colours; black outlines: hidden cells); only the encoder initialises the BCP student.}
\label{fig:overview}
\end{figure*}

Each dataset provides a labelled set $\mathcal{D}_l=\{(x_i^l, y_i^l)\}_{i=1}^{N_l}$ and an unlabelled set $\mathcal{D}_u=\{x_j^u\}_{j=1}^{N_u}$ of H\&E images. Following DPFR \citep{yu2026dpfr}, each instance annotation is converted into a ternary map: every gland is eroded by a disk of radius 2 pixels to give its interior, the ring between the dilated and the eroded gland forms its contour, and the remaining pixels are background \citep{qu2019fullnet}; and the segmentation network is a CE-Net \citep{gu2019net} with a ResNet34 encoder \citep{he2016resnet} that maps an RGB image to per-pixel probabilities of the three classes. As illustrated in \cref{fig:overview}, \Method{} consists of two stages. In stage~1, the encoder is pretrained on $\mathcal{D}_l\cup\mathcal{D}_u$ without reading any annotation, by predicting multi-scale foundation-feature targets (\cref{sec:targets}) from masked inputs (\cref{sec:mfp}). In stage~2, the pretrained encoder initialises a BCP mean teacher trained on the labelled and unlabelled images (\cref{sec:stage2}). At inference, only the CE-Net is applied, followed by instance post-processing (\cref{sec:decoding}). The complete procedure is given in \cref{alg:train}.

\begin{algorithm}[!b]
\caption{\Method{} encoder priming followed by BCP training under the framework schedule.}
\label{alg:train}
\small
\begin{algorithmic}[1]
\Require training images $\mathcal{D}_l\cup\mathcal{D}_u$, annotations of $\mathcal{D}_l$, frozen foundation model $\phi$, ImageNet-initialised encoder $f$
\Statex \textit{Stage 1: \Method{} (annotations are not read)}
\For{$t=1,\dots,20{,}000$}
 \State sample $448\times448$ crops $x$ from $\mathcal{D}_l\cup\mathcal{D}_u$ and block masks $m$ covering $\geq35\%$
 \State $(t^{16},t^{32})\gets$ targets from $\phi(x)$ (\cref{eq:targets}); $(h^{16},h^{32})\gets f(\tilde x)$
 \State update $f$, $g_{16}$ and $g_{32}$ with AdamW on $\mathcal{L}_{\mathrm{pre}}$ (\cref{eq:pre})
\EndFor
\State re-estimate the batch-normalisation statistics of $f$; discard $g_{16}$, $g_{32}$ and $\phi$
\Statex \textit{Stage 2: BCP mean teacher (framework schedule)}
\State initialise the student CE-Net with encoder $f$
\State warm up for 250 epochs on copy-paste mixtures of annotated crops
\State copy the best warm-up checkpoint to the student and the EMA teacher
\For{epoch $=251,\dots,1000$}
 \State mix annotated and unannotated crops in both directions; label unannotated regions by the teacher's argmax (loss weight 0.5)
 \State update the student on $(\mathrm{CE}+\mathrm{Dice})/2$; update the teacher as an EMA (decay 0.99)
\EndFor
\State \Return the student checkpoint with the best validation pixel mean IoU from epoch 500
\end{algorithmic}
\end{algorithm}

\subsection{Multi-scale foundation-feature targets}\label{sec:targets}
Let $\phi$ denote the frozen Phikon-v2 ViT-L/16 \citep{filiot2024phikonv2}. For a $448\times448$ crop $x$, $\phi$ produces a $28\times28$ grid of 1024-dimensional patch tokens at output stride 16, which matches the spatial grid of ResNet34 layer3. Because the CE-Net decoder starts from layer4 at stride 32, we additionally pool the tokens to the grid of that stage. The two targets are
\begin{equation}
\begin{aligned}
t^{16}&=\mathrm{LN}\big(\phi(x)\big)\in\mathbb{R}^{1024\times28\times28},\\
t^{32}&=\mathrm{LN}\big(\mathrm{AvgPool}_{2}(t^{16})\big)\in\mathbb{R}^{1024\times14\times14},
\end{aligned}
\label{eq:targets}
\end{equation}
where $\mathrm{LN}$ denotes per-token layer normalisation. Pooling aligns the second target with the encoder stage that feeds the decoder. Phikon-v2 receives the crop standardised with ImageNet channel statistics and the student receives intensities scaled to $[0,1]$; the class token is discarded, so only spatial patch tokens serve as targets, and images smaller than a crop are padded by reflection.

\subsection{Masked feature prediction}\label{sec:mfp}
\paragraph{Block masking} A binary mask $m\in\{0,1\}^{448\times448}$ is built from square blocks with sides of 64 or 128 pixels, whose corners are drawn uniformly and snapped to the 16-pixel token grid, until at least 35\% of the crop is covered. The encoder $f_\omega$ receives the masked crop
\begin{equation}
\tilde x=(1-m)\odot x+m\odot\bar x,
\label{eq:mask}
\end{equation}
where $\bar x$ is the per-channel mean colour of $x$, whereas the teacher observes the complete crop. The loss is computed at the hidden positions, where the encoder must predict the teacher's features of the intact tissue from the visible context.

\paragraph{Predictors} Let $h^{16}\in\mathbb{R}^{256\times28\times28}$ and $h^{32}\in\mathbb{R}^{512\times14\times14}$ denote the layer3 and layer4 features of $f_\omega(\tilde x)$. For each stride $s\in\mathcal{S}=\{16,32\}$, a lightweight convolutional predictor $g_s$ receives $h^s$ together with the hidden fraction of each cell, $m_s=\mathrm{AvgPool}_s(m)$, and a two-dimensional positional encoding, and regresses the 1024-dimensional target $t^s$ (\ref{app:details}).

\paragraph{Coverage-weighted objective} The loss weights each cell by its hidden fraction:
\begin{equation}
\mathcal{L}_{\mathrm{pre}}=\frac{1}{|\mathcal{S}|}\sum_{s\in\mathcal{S}}\frac{\sum_{b,p} m_s(b,p)\,e_s(b,p)}{\sum_{b,p}m_s(b,p)},
\label{eq:pre}
\end{equation}
where $e_s(b,p)=\frac{1}{C}\sum_{c=1}^{C}\ell_{1}^{\mathrm{smooth}}\big(g_s(h^s,m_s)_{c}(b,p)-t^s_{c}(b,p)\big)$ is the prediction error of cell $p$ in sample $b$, $C=1024$, and the smooth-$\ell_1$ transition is set to 1. Stride-16 cells are either fully hidden or visible, whereas stride-32 cells can be partially hidden and contribute in proportion to their hidden area ($1/4$, $1/2$, $3/4$ or $1$). Two variants serve as ablations in \cref{sec:ablation}: dense prediction, in which the encoder receives the intact crop and every cell has unit weight, and single-scale prediction with $\mathcal{S}=\{16\}$.

\paragraph{Optimisation} Starting from ImageNet weights, $f_\omega$ and $\{g_s\}$ are trained for 20{,}000 steps on uniformly sampled crops from $\mathcal{D}_l\cup\mathcal{D}_u$ with random dihedral transformations, using AdamW with learning rates of $10^{-4}$ for the encoder and $5\times10^{-4}$ for the predictors. The batch-normalisation statistics of the encoder are then re-estimated on unmasked crops, and the predictors and the foundation model are discarded. One encoder is pretrained per dataset and shared by all training runs.

\subsection{Design rationale and cost}\label{sec:rationale}
Four choices shape the objective. \emph{Foundation-model targets.} Pixel targets reward the reconstruction of stain and texture, and an EMA teacher generates targets from the evolving student itself; a frozen pathology model instead supplies spatial targets learned through prior training on millions of histology tiles. \cref{sec:probe} compares \Method{} with an in-domain I-JEPA recipe that uses EMA targets. \emph{Masked input.} Hiding blocks of the crop turns feature matching into prediction: the encoder predicts the teacher's features of hidden tissue from the visible tissue around each masked region. \emph{Two strides.} The stride-16 target keeps the teacher's native resolution, and the stride-32 target supervises the stage whose features enter the CE-Net decoder, so that both stages used by the segmenter are primed. \emph{Batch-normalisation re-estimation.} Masked crops shift the activation statistics of the encoder; re-estimating them on intact crops aligns the primed encoder with the unmasked images it receives in stage~2.

Stage~1 runs the foundation model once per training crop, $20{,}000$ steps of 16 crops per dataset, and takes about 1.5~h on one GPU. The pretrained encoder is then shared by all semi-supervised runs on that dataset, which involve no foundation-model computation; a teacher used during task training would instead run at every step of every run, and a foundation-model backbone at every inference (\cref{sec:cost}).

\textit{Target normalisation and loss.} Following MaskDistill \citep{peng2022unified} and feature distillation \citep{wei2022contrastive}, targets are layer-normalised teacher tokens regressed with a smooth-$\ell_1$ loss. Layer normalisation gives every target token zero mean, unit variance and hence a fixed norm of $\sqrt{C}$, which removes differences in norm between tokens and places the stride-16 and pooled stride-32 targets on a common scale; the smooth-$\ell_1$ loss then limits the influence of the few channels with large prediction errors. A cosine objective, which would constrain only the direction of each prediction, was not evaluated.

\subsection{Semi-supervised training}\label{sec:stage2}
The pretrained encoder initialises the student CE-Net $S_{\theta_s}$, whose decoder and bottleneck modules are initialised as in the ImageNet baseline, and the teacher $S_{\theta_t}$ is updated as an EMA of the student,
\begin{equation}
\theta_t \leftarrow \beta\,\theta_t + (1-\beta)\,\theta_s,\qquad \beta=0.99.
\label{eq:ema}
\end{equation}
Following BCP \citep{bai2023bcp}, a square of side $\lfloor 2H/3\rfloor$ is pasted at a random position from one crop into another in both directions, mixing labelled and unlabelled crops. Unlabelled regions are supervised by the teacher's argmax pseudo-labels with weight $\lambda_u=0.5$, and each mixture is supervised by the mean of a soft Dice loss and a cross-entropy normalised separately inside and outside the pasted square.

We adopt two training schedules. The framework schedule follows the released DPFR recipe for CE-Net: Adam with a learning rate of $5\times10^{-4}$ and weight decay $10^{-4}$, batch size 8, and 1000 epochs, of which the first 250 use only labelled mixtures; the best warm-up checkpoint initialises both student and teacher for the semi-supervised phase, and the student with the highest validation pixel mean IoU from epoch 500 onwards is retained. The native BCP schedule follows the released BCP code, with SGD (learning rate 0.01, momentum 0.9), 12 labelled and 12 unlabelled crops per iteration, 10k labelled and 30k semi-supervised iterations, and BCP's checkpoint selection: the student with the highest validation pixel IoU during the labelled phase initialises student and teacher for the semi-supervised phase, and best-checkpoint tracking restarts at that point, with no further eligibility window. Under both schedules the evaluated network is the student, and validation pixel IoU averages the foreground and background IoU of each validation image over images.

\subsection{Inference and instance post-processing}\label{sec:decoding}
Test images are processed at native resolution with overlapping tiles ($416\times416$ with a stride of 208 pixels on GlaS and $512\times512$ with a stride of 256 pixels on CRAG), and the softmax outputs of the eight dihedral views are averaged. Touching glands are separated by marker-controlled watershed \citep{beucher1993watershed}: markers are the connected components of $\{P(\text{interior})>\tau\}$, they are flooded on $-P(\text{interior})$ within the predicted foreground, holes are filled and objects smaller than $A_{\min}$ pixels are removed. DPFR's released post-processing takes the connected components of the predicted interior, removes those smaller than $A_{\min}$ pixels and dilates the remaining objects into the background by a disk (radius 3 pixels on GlaS and 2 on CRAG). The post-processing rule is selected on the validation set from a family comprising the watershed and the released rule over a grid of $\tau$ and $A_{\min}$. On GlaS we use the released rule with a minimum area of 1290 pixels, and on CRAG the watershed with $\tau=0.5$ and $A_{\min}=2400$, for both initialisations and for every method compared on the test sets; the released CRAG comparator analysed in \cref{sec:postproc} uses its default minimum area of 20 pixels.


\section{Experiments}

\subsection{Experimental setup}
\begin{figure*}[!tbp]
\centering\includegraphics[width=\textwidth]{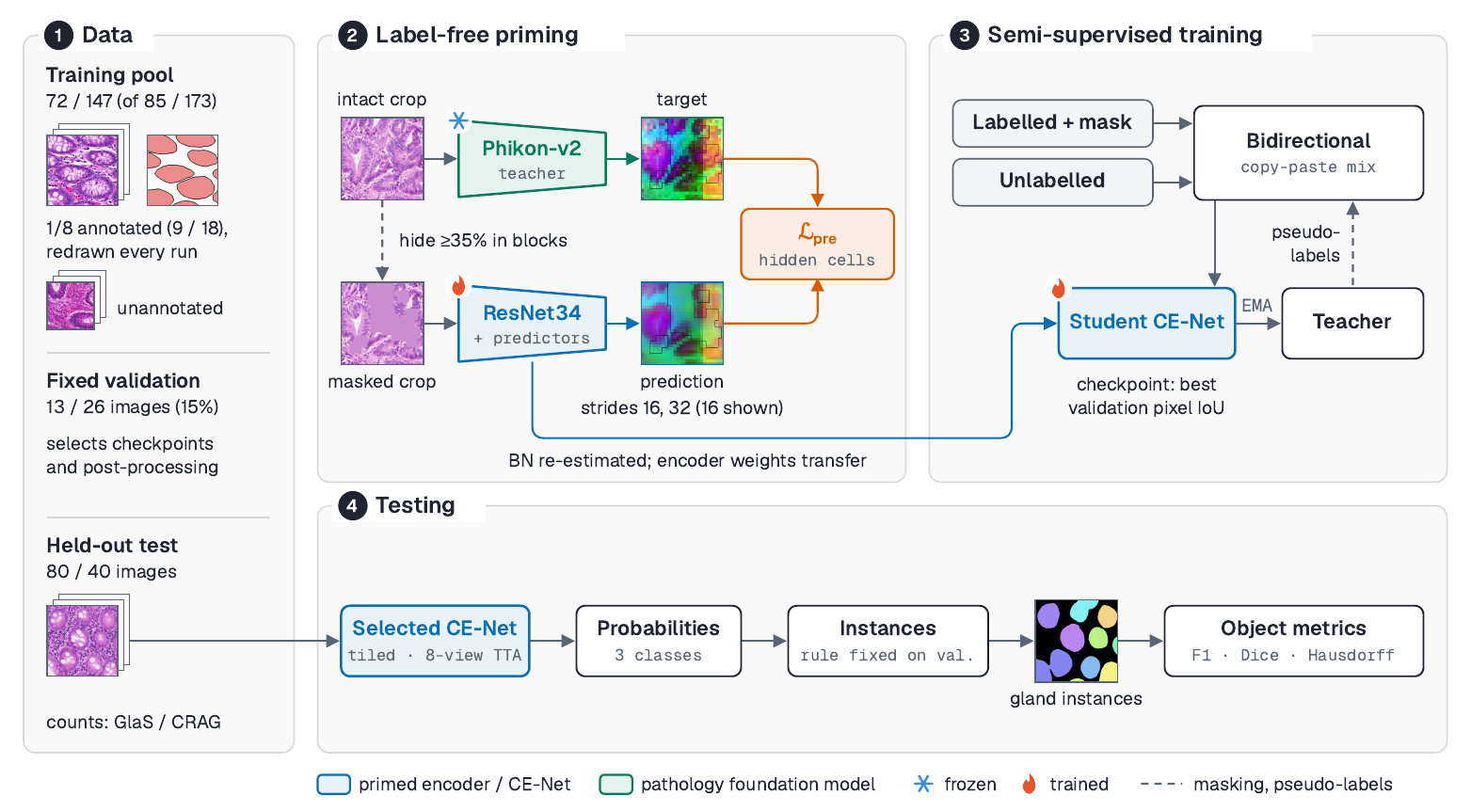}
\caption{Experimental workflow. (1)~Each training set is split into a training pool, 1/8 annotated, and a validation set. (2)~Without annotations, the encoder learns to predict frozen Phikon-v2 features of masked tissue. (3)~The primed encoder initialises the BCP student. (4)~The selected CE-Net is evaluated on the test sets.}
\label{fig:workflow}
\end{figure*}

\cref{fig:workflow} in \cref{app:selection} summarises the experimental workflow, from the data splits through label-free priming and semi-supervised training to test-set evaluation.

\subsubsection{Datasets}
\textbf{GlaS dataset} \citep{sirinukunwattana2017gland} comprises 165 H\&E-stained colorectal cancer images of $430\times567$ to $522\times775$ pixels, split into 85 training and 80 test images. \textbf{CRAG dataset} \citep{graham2019mild} contains 213 images of about $1512\times1516$ pixels from 38 colorectal cancer whole-slide images, with 173 training and 40 test images. Following DPFR, 15\% of the training images form a fixed validation set (13 GlaS and 26 CRAG images) used for checkpoint and post-processing selection. Of the remaining 72 and 147 images, 1/8 (9 and 18) or 1/4 (18 and 36) are annotated, and the annotated subset is redrawn for every run. \cref{tab:splits} lists how each stage uses these images and their annotations; validation and test images never enter stage-1 pretraining or semi-supervised training.


\begin{table}[!tbp]
\centering
\caption{Use of images and annotations per dataset (1/8 labelled setting).}
\label{tab:splits}
\footnotesize
\setlength{\tabcolsep}{4pt}
\begin{tabularx}{\columnwidth}{@{}Xcc@{}}
\toprule
& GlaS & CRAG\\
\midrule
Official training / test images & 85 / 80 & 173 / 40\\
Validation images (annotated; selection only) & 13 & 26\\
Training pool (stage~1, stage~2) & 72 & 147\\
\quad Annotations read in stage~1 & 0 & 0\\
\quad Annotated images in stage~2 (1/8; 1/4) & 9; 18 & 18; 36\\
Diagnostic linear probe (\cref{sec:probe}) & 72 annotated & 147 annotated\\
Test units for bootstrap & 12 patients & 40 images\\
\bottomrule
\end{tabularx}
\end{table}

\subsubsection{Implementation details}
All experiments were implemented in PyTorch 2.2 with Transformers 4.49 and scikit-image 0.26 and run on NVIDIA RTX 4090 GPUs. In stage~1, crops of $448\times448$ pixels are sampled uniformly from all training images of a dataset, with random dihedral transformations, and the encoder and predictors are trained with AdamW (weight decay 0.05, 500 warm-up steps followed by cosine decay, gradient-norm clipping at 3, bfloat16 arithmetic) at a batch size of 16. In stage~2, training crops are $416\times416$ pixels on GlaS and $512\times512$ on CRAG with random affine augmentation; the framework schedule uses Adam with batch size 8, and BCP's native schedule uses SGD with batch size 24 (\cref{sec:stage2}). ImageNet-initialised and primed students receive identical stage-2 input, RGB values scaled to $[0,1]$ without ImageNet mean and standard-deviation normalisation, following the released DPFR code that defines the benchmark protocol. The ImageNet-initialised encoder starts from the torchvision weights with their original batch-normalisation statistics, whereas re-estimating these statistics on H\&E crops is the final step of \Method{}'s stage~1 and therefore part of the method; the linear probe of \cref{sec:probe} gives each encoder the input normalisation it was trained with (\ref{app:details}). Under the framework schedule, the checkpoint with the highest validation pixel mean IoU from epoch 500 onwards is retained; under the native schedule, BCP's own checkpoint selection is used. At test time, every method uses the same tiling, eight-view test-time augmentation and instance post-processing (\cref{sec:decoding}). Stage-1 pretraining takes about 1.5~h per dataset, and a stage-2 run under the framework schedule about 2.5~h. \cref{tab:settings} (\ref{app:details}) gives the framework-schedule settings.

\begin{table}[!t]
\centering\small
\caption{\Method{} pretraining, BCP framework-schedule training and inference settings.}
\label{tab:settings}
\setlength{\tabcolsep}{2pt}\footnotesize
\begin{tabular}{@{}>{\raggedright\arraybackslash}p{0.22\linewidth}>{\raggedright\arraybackslash}p{0.37\linewidth}>{\raggedright\arraybackslash}p{0.37\linewidth}@{}}
\toprule
& Stage 1 (\Method{}) & Stage 2 (BCP)\\
\midrule
Data & training images, no annotations & 1/8 or 1/4 annotated, rest unannotated\\
Input & $448\times448$ crops, dihedral augmentation & $416\times416$ (GlaS), $512\times512$ (CRAG), affine augmentation\\
Target and loss & Phikon-v2 tokens at strides 16 and 32; smooth-$\ell_1$ on hidden cells & $(\mathrm{CE}+\mathrm{Dice})/2$ on copy-paste mixtures\\
Masking or mixing & $\geq$35\% in 64/128-pixel blocks & square of side $2/3$ crop at a random position\\
Optimiser & AdamW; learning rate $10^{-4}$ (encoder), $5\times10^{-4}$ (predictors); weight decay 0.05 & Adam; learning rate $5\times10^{-4}$; weight decay $10^{-4}$\\
Schedule & 20{,}000 steps, batch 16, cosine decay & 1000 epochs (250 annotated-only warm-up), batch 8\\
Teacher & frozen Phikon-v2 (303M parameters) & EMA of the student, decay 0.99\\
Checkpoint & last & best validation pixel mean IoU, epoch $\geq$500\\
Inference & -- & tiled, eight views; post-processing chosen on validation\\
\bottomrule
\end{tabular}
\end{table}

\subsubsection{Compared methods}
We re-trained the five methods with released training code, the annotated-only CE-Net (RFS), URPC \citep{luo2021urpc}, EVIL \citep{chen2024evidence}, DPFR \citep{yu2026dpfr} and BCP \citep{bai2023bcp}, on the same CE-Net ResNet34 with their released schedules, losses and checkpoint selection, and evaluated with the same test-time pipeline. We further compare \Method{} with in-domain I-JEPA pretraining \citep{assran2023ijepa} on the same unlabelled images. \cref{tab:reported} (\ref{app:selection}) reproduces the wider published comparison of \citet{yu2026dpfr}, which also includes CAT \citep{wang2023cat}, CDMA+ \citep{zhong2024semi}, ILECGJL \citep{wang2024incomplete}, DCCL-Seg \citep{yu2025semi} and the fully supervised CE-Net.

\subsubsection{Evaluation metrics and statistical analysis}
Following the GlaS challenge \citep{sirinukunwattana2017gland}, we evaluate segmented gland instances with three object-level metrics, computed with DPFR's released evaluation code. Both masks are first relabelled into 8-connected objects. Each predicted gland is assigned to the reference gland it overlaps most, and it is a true positive if it covers at least half of that reference gland's area; at most one prediction, the one with the largest overlap, is retained per reference gland. Unmatched predictions are false positives (FP) and unmatched reference glands false negatives (FN). Object F1 measures detection,
\begin{equation}
\mathrm{O.F1}=\frac{2\,TP}{2\,TP+FP+FN}.
\end{equation}
Object Dice and object Hausdorff distance measure the shape agreement of matched objects, weighting each object by its area. With reference glands $G_i$, predicted glands $S_j$, $G^*(S_j)$ the reference gland that maximally overlaps $S_j$ and $S^*(G_i)$ the prediction that maximally overlaps $G_i$,
\begin{equation}
\mathrm{O.Dice}=\tfrac{1}{2}\Big[\textstyle\sum_i \gamma_i\,\mathrm{Dice}\big(G_i,S^*(G_i)\big)+\sum_j \sigma_j\,\mathrm{Dice}\big(G^*(S_j),S_j\big)\Big],
\end{equation}
where $\gamma_i=|G_i|/\sum_k|G_k|$ and $\sigma_j=|S_j|/\sum_k|S_k|$, an object without an overlapping partner contributes a Dice of zero, and the area weights are pooled over all images of a test set. O.HD is defined in the same way with the Hausdorff distance in place of the Dice coefficient, using the nearest object of the other mask when no partner overlaps, and is reported in pixels. Higher O.F1 and O.Dice and lower O.HD are better. To isolate the effect of pretraining, the two BCP models of each pair share the annotated subset, the initialisation of the non-encoder layers and all data sampling, and differ only in the initial encoder weights. Object F1 is computed per dataset by pooling object matches over all test images. We trained 16 paired runs per dataset under the framework schedule and eight under the native BCP schedule. For run $k$, the primary observation is $d_k=\tfrac{1}{2}\big(\Delta^{\mathrm{GlaS}}_k+\Delta^{\mathrm{CRAG}}_k\big)$, where $\Delta_k$ is the \Method{} minus ImageNet difference in test O.F1 of that run's pair; we report the mean of $d_k$ with a two-sided paired 95\% $t$-interval, which describes repeated training on the fixed benchmark test sets with the stage-1 encoder of each dataset held fixed, together with the per-dataset intervals. Variation across test cases is quantified with a paired cluster bootstrap (10{,}000 draws) whose unit is the patient on GlaS (12 test patients) and the image on CRAG (40 test images), either with the 16 runs fixed or with runs and test units resampled jointly; bootstrap intervals are reported around the observed difference. The instance post-processing family and the earliest epoch eligible for checkpoint selection were informed by earlier evaluations of copy-paste models on the test sets, and the stage-1 configuration was chosen on validation runs 1--8; runs 9--16 were then trained with all choices fixed (\ref{app:selection}). Ablations are evaluated on the validation set. As metrics that penalise merged and split objects more directly, we additionally report the aggregated Jaccard index (AJI) \citep{kumar2017dataset} and panoptic quality, $\mathrm{PQ} = \mathrm{DQ} \times \mathrm{SQ}$, the product of detection and segmentation quality with matches at IoU $> 0.5$ \citep{kirillov2019panoptic}, and convert O.HD to micrometres with 0.620~\textmu m/pixel on GlaS and 0.55~\textmu m/pixel on CRAG.

\subsection{Effect of \Method{} pretraining}
\label{sec:paired}
Because \Method{} changes only the initial weights, its contribution can be isolated by pairing each run with an ImageNet-initialised run that shares the annotated subset, schedule, checkpoint selection, post-processing and deployed network (\cref{tab:main}). \Method{} improves the mean test O.F1 by \TestDMeanAbs{} points \ci{\TestDLo}{\TestDHi}, with a positive difference in \TestPos{} of the 16 paired runs (\cref{fig:teaser}b); in runs 9--16, trained after all design and selection choices had been fixed, the gain is \TestDNineMeanAbs{} points \ci{\TestDNineLo}{\TestDNineHi}. The gain is largest on CRAG, where O.F1 rises from \TestBaseCRAGFMean\% to \TestOursCRAGFMean\% (\TestDCRAGMean{} points, \ci{\TestDCRAGLo}{\TestDCRAGHi}). On GlaS, O.F1 rises from \TestBaseGlaSFMean\% to \TestOursGlaSFMean\% (\TestDGlaSMean{} points, \ci{\TestDGlaSLo}{\TestDGlaSHi}). O.Dice increases and O.HD decreases on both datasets. Resampling test cases with the runs fixed gives bootstrap intervals of \ci{\CBootGlaSCaseLo}{\CBootGlaSCaseHi} points over the 12 GlaS test patients and \ci{\CBootCRAGCaseLo}{\CBootCRAGCaseHi} over the 40 CRAG test images; resampling runs and test cases jointly gives \ci{\CBootCRAGCrossLo}{\CBootCRAGCrossHi} on CRAG and \ci{\CBootGlaSCrossLo}{\CBootGlaSCrossHi} on GlaS. On GlaS, the gain is of the same size on the harder Test~B split as on Test~A (+0.41 and +0.52 points) and on malignant as on benign images (+0.47 and +0.53 points; \cref{tab:main}); as for GlaS as a whole, the run-level intervals of each subset include zero. CRAG provides no grade annotation. Metrics that penalise merged and split glands more directly move in the same direction (\cref{tab:instance}). On CRAG, PQ, DQ and image-mean AJI improve with intervals above zero, and on GlaS image-mean AJI and SQ do. The gain lies mainly in detection, with DQ rising more than SQ, which is consistent with the fewer missed and merged glands found in the error analysis (\cref{sec:postproc}).

\begin{table*}[!tbp]
\centering
\caption{Instance-level metrics of BCP with ImageNet and \Method{} initialisation (framework schedule, 1/8 labelled, 16 paired runs). AJI: aggregated Jaccard index \citep{kumar2017dataset}, pooled over all test images of a run or averaged per image; PQ $=$ DQ $\times$ SQ, panoptic, detection and segmentation quality with matches at IoU $>0.5$ \citep{kirillov2019panoptic}, pooled over the test images of each run; O.HD: object Hausdorff distance of the released evaluator, converted with 0.620~\textmu m/pixel (GlaS) and 0.55~\textmu m/pixel (CRAG). $\Delta$: \Method{} minus ImageNet [95\% CI]. \textbf{Bold}: CI excluding zero.}
\label{tab:instance}
\small
\begin{tabular*}{\textwidth}{@{\extracolsep{\fill}}lcccc@{}}
\toprule
 & \multicolumn{2}{c}{GlaS} & \multicolumn{2}{c}{CRAG}\\
\cmidrule(lr){2-3}\cmidrule(l){4-5}
Metric & ImageNet $\rightarrow$ \Method{} & $\Delta$ [95\% CI] & ImageNet $\rightarrow$ \Method{} & $\Delta$ [95\% CI]\\
\midrule
AJI, pooled (\%) $\uparrow$     & 53.0 $\rightarrow$ 54.4 & $+$1.37 [$-$0.59, $+$3.33] & 48.0 $\rightarrow$ 51.5 & $+$3.53 [$-$0.76, $+$7.82]\\
AJI, image mean (\%) $\uparrow$ & 69.2 $\rightarrow$ 71.2 & \best{$+$1.91 [$+$0.16, $+$3.65]} & 61.8 $\rightarrow$ 64.1 & \best{$+$2.31 [$+$0.69, $+$3.94]}\\
PQ (\%) $\uparrow$              & 72.2 $\rightarrow$ 73.3 & $+$1.07 [$-$0.28, $+$2.43] & 66.0 $\rightarrow$ 67.6 & \best{$+$1.56 [$+$0.46, $+$2.65]}\\
DQ (\%) $\uparrow$              & 82.4 $\rightarrow$ 83.3 & $+$0.92 [$-$0.54, $+$2.38] & 77.3 $\rightarrow$ 78.7 & \best{$+$1.49 [$+$0.37, $+$2.60]}\\
SQ (\%) $\uparrow$              & 87.7 $\rightarrow$ 88.0 & \best{$+$0.32 [$+$0.02, $+$0.62]} & 85.5 $\rightarrow$ 85.8 & $+$0.35 [$-$0.09, $+$0.79]\\
O.HD (\textmu m) $\downarrow$   & 51.3 $\rightarrow$ 47.5 & $-$3.80 [$-$7.73, $+$0.13] & 117.1 $\rightarrow$ 109.4 & $-$7.70 [$-$19.93, $+$4.53]\\
\bottomrule
\end{tabular*}
\end{table*}

\begin{table}[!tbp]
\centering
\caption{Paired test results of \Method{} and ImageNet initialisation for BCP (framework schedule, 1/8 labelled). Mean $\pm$ 95\% CI half-width; $\Delta$: \Method{} minus ImageNet [95\% CI], O.F1 averaged equally over datasets. GlaS subsets: mean O.F1 over the 16 runs on the official Test~A and Test~B splits and on benign and malignant test images, with the number of images in parentheses. \textbf{Bold}: CI excluding zero.}
\label{tab:main}
\setlength{\tabcolsep}{3pt}
\resizebox{\columnwidth}{!}{%
\begin{tabular}{@{}lccc@{}}
\toprule
Metric & ImageNet & \Method{} & $\Delta$ [95\% CI]\\
\midrule
\multicolumn{4}{@{}l}{\textit{GlaS}}\\
O.F1 (\%) $\uparrow$ & \pmt{\TestBaseGlaSFMean}{\TestBaseGlaSFPm} & \pmt{\TestOursGlaSFMean}{\TestOursGlaSFPm} & \dci{\TestDGlaSMean}{\TestDGlaSLo}{\TestDGlaSHi}\\
O.Dice (\%) $\uparrow$ & \pmt{\TestBaseGlaSDiceMean}{\TestBaseGlaSDicePm} & \pmt{\TestOursGlaSDiceMean}{\TestOursGlaSDicePm} & \dci{\TestDDiceGlaSMean}{\TestDDiceGlaSLo}{\TestDDiceGlaSHi}\\
O.HD (px) $\downarrow$ & \pmt{\TestBaseGlaSHDMean}{\TestBaseGlaSHDPm} & \pmt{\TestOursGlaSHDMean}{\TestOursGlaSHDPm} & \dci{\TestDHDGlaSMean}{\TestDHDGlaSLo}{\TestDHDGlaSHi}\\
\addlinespace
\multicolumn{4}{@{}l}{\textit{CRAG}}\\
O.F1 (\%) $\uparrow$ & \pmt{\TestBaseCRAGFMean}{\TestBaseCRAGFPm} & \pmt{\TestOursCRAGFMean}{\TestOursCRAGFPm} & \best{\dci{\TestDCRAGMean}{\TestDCRAGLo}{\TestDCRAGHi}}\\
O.Dice (\%) $\uparrow$ & \pmt{\TestBaseCRAGDiceMean}{\TestBaseCRAGDicePm} & \pmt{\TestOursCRAGDiceMean}{\TestOursCRAGDicePm} & \dci{\TestDDiceCRAGMean}{\TestDDiceCRAGLo}{\TestDDiceCRAGHi}\\
O.HD (px) $\downarrow$ & \pmt{\TestBaseCRAGHDMean}{\TestBaseCRAGHDPm} & \pmt{\TestOursCRAGHDMean}{\TestOursCRAGHDPm} & \dci{\TestDHDCRAGMean}{\TestDHDCRAGLo}{\TestDHDCRAGHi}\\
\midrule
\multicolumn{2}{@{}l}{\textit{O.F1 $\Delta$ [95\% CI]}} & GlaS & CRAG\\
\cmidrule(l){3-4}
\multicolumn{2}{@{}l}{Runs 1--8} & \dci{\TestDEightGlaSMean}{\TestDEightGlaSLo}{\TestDEightGlaSHi} & \dci{\TestDEightCRAGMean}{\TestDEightCRAGLo}{\TestDEightCRAGHi}\\
\multicolumn{2}{@{}l}{Runs 9--16 (all choices fixed)} & \dci{\TestDNineGlaSMean}{\TestDNineGlaSLo}{\TestDNineGlaSHi} & \best{\dci{\TestDNineCRAGMean}{\TestDNineCRAGLo}{\TestDNineCRAGHi}}\\
\multicolumn{2}{@{}l}{Test-unit bootstrap (16 runs)} & \best{\dci{\TestDGlaSMean}{\CBootGlaSCaseLo}{\CBootGlaSCaseHi}} & \best{\dci{\TestDCRAGMean}{\CBootCRAGCaseLo}{\CBootCRAGCaseHi}}\\
\multicolumn{2}{@{}l}{Runs and test units resampled} & \dci{\TestDGlaSMean}{\CBootGlaSCrossLo}{\CBootGlaSCrossHi} & \best{\dci{\TestDCRAGMean}{\CBootCRAGCrossLo}{\CBootCRAGCrossHi}}\\
\midrule
\multicolumn{4}{@{}l}{\textit{GlaS subsets, O.F1 (\%)}}\\
Test A (60) & 88.17 & 88.68 & $+$0.52 [$-$0.60, $+$1.64]\\
Test B (20) & 79.08 & 79.49 & $+$0.41 [$-$0.82, $+$1.65]\\
Benign (37) & 90.41 & 90.93 & $+$0.53 [$-$0.58, $+$1.63]\\
Malignant (43) & 80.44 & 80.91 & $+$0.47 [$-$0.94, $+$1.89]\\
\midrule
\multicolumn{4}{@{}l}{\textit{O.F1 $\Delta$ [95\% CI], GlaS and CRAG averaged}}\\
\multicolumn{2}{@{}l}{Primary (16 runs)} & \multicolumn{2}{c}{\best{\dci{\TestDMean}{\TestDLo}{\TestDHi}}}\\
\multicolumn{2}{@{}l}{Runs 1--8} & \multicolumn{2}{c}{\dci{\TestDEightMean}{\TestDEightLo}{\TestDEightHi}}\\
\multicolumn{2}{@{}l}{Runs 9--16} & \multicolumn{2}{c}{\best{\dci{\TestDNineMean}{\TestDNineLo}{\TestDNineHi}}}\\
\bottomrule
\end{tabular}%
}
\end{table}

\subsubsection{Training dynamics}
\begin{figure*}[!tp]
\centering\includegraphics[width=\textwidth]{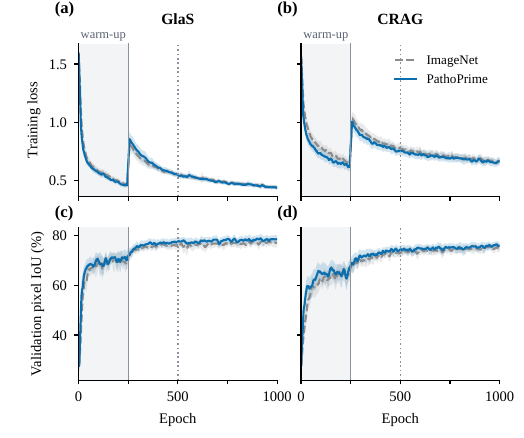}
\caption{Primed encoders lead in validation IoU early in training. Training loss (top) and validation pixel IoU (bottom): mean of 16 runs per arm with 95\% bands, 11-epoch moving average. Shaded: labelled warm-up; dotted: start of checkpoint selection.}
\label{fig:convergence}
\end{figure*}

\cref{fig:convergence} compares the stage-2 training dynamics averaged over the 16 paired runs. \Method{} starts the labelled warm-up with a lower training loss and a higher validation IoU (\ConvGlaSOursFifty\% vs.\ \ConvGlaSBaseFifty\% on GlaS and \ConvCRAGOursFifty\% vs.\ \ConvCRAGBaseFifty\% on CRAG at epoch~50). At the end of the warm-up (epoch~250) the two initialisations are within 1.2 points of each other (\ConvGlaSOursTwoFifty\% vs.\ \ConvGlaSBaseTwoFifty\% on GlaS and \ConvCRAGOursTwoFifty\% vs.\ \ConvCRAGBaseTwoFifty\% on CRAG), and once unlabelled images are introduced, \Method{} leads again at the start of the checkpoint-selection window (\ConvGlaSOursFiveHundred\% vs.\ \ConvGlaSBaseFiveHundred\% on GlaS and \ConvCRAGOursFiveHundred\% vs.\ \ConvCRAGBaseFiveHundred\% on CRAG at epoch~500).

\subsubsection{Qualitative analysis}
\begin{figure*}[!tp]
\centering\includegraphics[width=\textwidth]{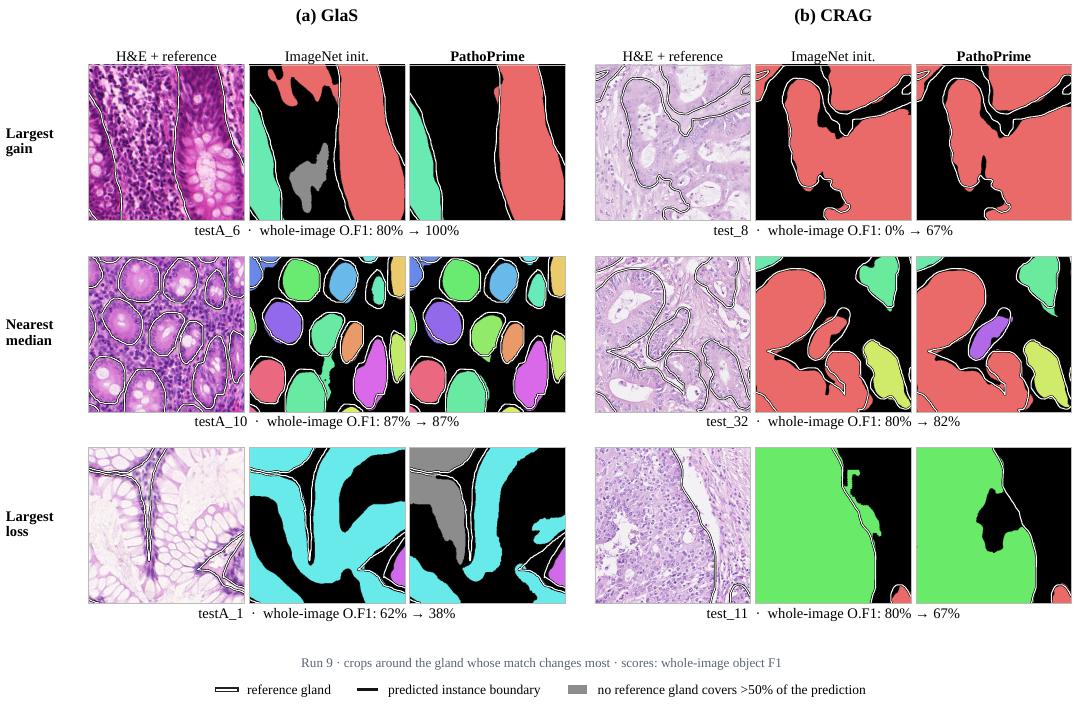}
\caption{Test images with the largest gain, the median change and the largest loss in whole-image object F1 after priming. White outlines: reference glands; colours: matched reference gland; grey: unmatched predictions.}
\label{fig:qual}
\end{figure*}

\cref{fig:qual} presents qualitative comparisons from run 9, whose \Method{} test object F1 averaged over the two datasets is nearest the median run; for each dataset it shows the images with the largest gain, the change nearest the median and the largest loss, each cropped around the gland whose match changed most, with scores computed on the whole image. In the gain examples, priming removes stromal false positives or reduces the fragmentation of a large gland; the loss examples include the over-splitting of a mucin-filled gland. In the median run, pretraining improves the per-image O.F1 on 28 of 80 GlaS and 23 of 40 CRAG test images and lowers it on 19 and 4.

\subsection{Comparison with semi-supervised methods}\label{sec:sota}
\cref{tab:published} compares \Method{} with semi-supervised methods that release training code, each re-trained on the same CE-Net ResNet34 with its released schedule, loss and checkpoint selection, and evaluated with annotated subsets drawn from the same runs and with the same test-time pipeline and instance post-processing. Under this common protocol, BCP primed with \Method{} achieves the highest mean O.F1 and O.Dice on both datasets and the lowest O.HD on GlaS, with O.F1 of \ETwoGsGlaSF\% on GlaS and \ETwoGsCRAGF\% on CRAG, ahead of EVIL (84.68\% and 81.35\%), the annotated-only CE-Net (83.92\% and 77.12\%) and URPC (81.88\% and 76.56\%). DPFR, trained with its released code, reaches 76.99\% and 50.06\%; two of its four CRAG runs did not converge and remain in the mean: no trained checkpoint is available, and our reconstructions of the incomplete released code are described in Appendix~A. Over the same eight native-schedule runs, priming improves ImageNet-initialised BCP (\ETwoBcpSGlaSF\% and \ETwoBcpSCRAGF\%) by \ETwoDMeanAbs{} points on average \ci{\ETwoDLo}{\ETwoDHi}. Restricted to runs 1--4, whose annotated subsets every method shares, primed BCP reaches \ETwoFourOursGlaS\% on GlaS and \ETwoFourOursCRAG\% on CRAG against \ETwoFourBaseGlaS\% and \ETwoFourBaseCRAG\% for ImageNet-initialised BCP, so the ranking holds on common subsets, with the margin on GlaS within run-to-run variation and the paired estimate of \cref{sec:paired} carrying the inferential weight. The native SGD schedule gives higher O.F1 on CRAG and the framework schedule on GlaS, for both initialisations. \ref{app:selection} reproduces the values reported by \citet{yu2026dpfr} (\cref{tab:reported}) and reports our ResNet101 reproduction of DPFR.

\begin{table*}[!t]
\centering
\caption{Test results of CE-Net ResNet34 methods re-trained on GlaS and CRAG with 1/8 labelled data (BCP: native schedule). Mean $\pm$ 95\% CI half-width; O.HD in pixels. \textbf{Bold}/\underline{underline}: best/second best; RFS: labelled images only.}
\label{tab:published}
\setlength{\tabcolsep}{4pt}
\renewcommand{\arraystretch}{1.08}
\footnotesize
\begin{tabular}{@{}lcccccc@{}}
\toprule
& \multicolumn{3}{c}{GlaS} & \multicolumn{3}{c}{CRAG}\\
\cmidrule(lr){2-4}\cmidrule(l){5-7}
Method & O.F1 (\%) $\uparrow$ & O.Dice (\%) $\uparrow$ & O.HD $\downarrow$ & O.F1 (\%) $\uparrow$ & O.Dice (\%) $\uparrow$ & O.HD $\downarrow$\\
\midrule
RFS \citep{gu2019net} (4 runs)   & \pmt{83.92}{3.01} & \pmt{80.17}{3.76} & \pmt{122.67}{36.58} & \pmt{77.12}{2.54} & \pmt{78.88}{3.02} & \pmt{251.73}{46.31}\\
URPC \citep{luo2021urpc} (4 runs)  & \pmt{81.88}{7.83} & \pmt{75.79}{8.31} & \pmt{147.55}{64.61} & \pmt{76.56}{1.13} & \pmt{76.72}{3.99} & \pmt{266.06}{70.71}\\
EVIL \citep{chen2024evidence} (4 runs) & \second{\pmt{84.68}{9.02}} & \pmt{78.92}{7.70} & \pmt{135.25}{47.09} & \pmt{81.35}{4.94} & \pmt{82.06}{8.55} & \pmt{219.94}{123.53}\\
DPFR \citep{yu2026dpfr} (4 runs)   & \pmt{76.99}{3.13} & \pmt{73.82}{3.66} & \pmt{172.78}{31.53} & \pmt{50.06}{48.93} & \pmt{56.79}{41.07} & \pmt{573.46}{697.70}\\
BCP \citep{bai2023bcp}, ImageNet (8 runs)             & \pmt{\ETwoBcpSGlaSF}{\ETwoBcpSGlaSFPm} & \second{\pmt{\ETwoBcpSGlaSDice}{\ETwoBcpSGlaSDicePm}} & \second{\pmt{\ETwoBcpSGlaSHD}{\ETwoBcpSGlaSHDPm}} & \second{\pmt{\ETwoBcpSCRAGF}{\ETwoBcpSCRAGFPm}} & \second{\pmt{\ETwoBcpSCRAGDice}{\ETwoBcpSCRAGDicePm}} & \best{\pmt{\ETwoBcpSCRAGHD}{\ETwoBcpSCRAGHDPm}}\\
BCP, \Method{} (ours, 8 runs)            & \best{\pmt{\ETwoGsGlaSF}{\ETwoGsGlaSFPm}} & \best{\pmt{\ETwoGsGlaSDice}{\ETwoGsGlaSDicePm}} & \best{\pmt{\ETwoGsGlaSHD}{\ETwoGsGlaSHDPm}} & \best{\pmt{\ETwoGsCRAGF}{\ETwoGsCRAGFPm}} & \best{\pmt{\ETwoGsCRAGDice}{\ETwoGsCRAGDicePm}} & \second{\pmt{\ETwoGsCRAGHD}{\ETwoGsCRAGHDPm}}\\
\bottomrule
\end{tabular}
\end{table*}

\begin{figure*}[!tp]
\centering
\includegraphics[width=\textwidth]{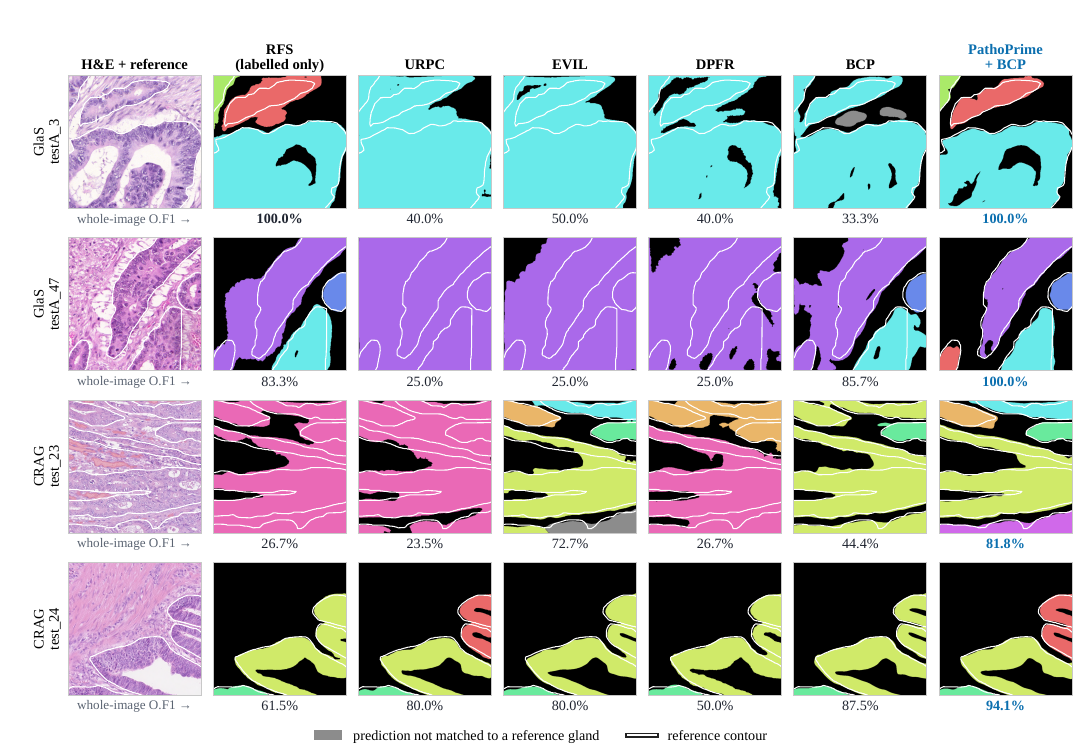}
\caption{Test images on which the re-trained methods differ most (run~1, 1/8 labelled). Among images with at least three glands, the images rank first and third per dataset by the object-F1 advantage of \Method{}+BCP over the mean of ImageNet BCP and DPFR. Grey: unmatched predictions.}
\label{fig:multimethod}
\end{figure*}

\cref{fig:multimethod} (\ref{app:selection}) shows test images on which the re-trained methods differ most. On several of these images, the methods trained from ImageNet initialisation merge neighbouring glands into a single object, whereas BCP primed with \Method{} separates them. Among test images with at least three reference glands, the images shown rank first and third by the whole-image object-F1 advantage of \Method{}+BCP over the mean of ImageNet-initialised BCP and DPFR in run~1; they illustrate large differences, and the balanced gain, median and loss cases of \cref{fig:qual} show typical behaviour.

\subsection{Priming other semi-supervised learners}\label{sec:dropin}
\Method{} changes only the initial encoder weights, so it applies unchanged to other semi-supervised learners. We primed URPC, EVIL and DPFR with the same stage-1 encoders, keeping each method's released schedule, losses and checkpoint selection, and paired every primed run with the ImageNet-initialised run of \cref{tab:published} that shares its annotated subset and seed (\cref{tab:dropin}). Priming raised the mean test O.F1 of URPC by +3.83 points \ci{+1.00}{+6.66} and of EVIL by +3.41 points \ci{+0.56}{+6.27}. For URPC, the gain is concentrated on CRAG, +7.46 points \ci{+6.15}{+8.77}, the same dataset on which priming helps BCP most, while EVIL gains on average on both datasets (+3.59 and +3.24 points). Primed EVIL reaches 88.27\% O.F1 on GlaS, the highest GlaS value among the 1/8-label re-trainings. For DPFR, priming removed the training failures on CRAG: the ImageNet-initialised runs range down to 8.4\% O.F1, whereas all four primed runs lie between 74.0\% and 77.2\%, raising the CRAG mean from 50.06\% to 76.29\%. Because the ImageNet runs vary so widely, the mean DPFR difference of +13.02 points has a wide interval \ci{$-$5.89}{+31.93}, and on GlaS DPFR is unchanged ($-$0.18 points).

\begin{table}[!t]
\centering
\caption{Test object F1 (\%) of semi-supervised methods initialised from ImageNet $\rightarrow$ \Method{} (1/8 labelled, released schedules, mean over 4 runs). $\Delta$: paired change in points averaged over GlaS and CRAG [95\% CI].}
\label{tab:dropin}
\setlength{\tabcolsep}{1.0pt}
\footnotesize
\begin{tabular}{@{}lccc@{}}
\toprule
Method & GlaS & CRAG & $\Delta$\\
\midrule
URPC & 81.88 $\rightarrow$ 82.08 & 76.56 $\rightarrow$ 84.02 & \dci{+3.83}{+1.00}{+6.66}\\
EVIL & 84.68 $\rightarrow$ 88.27 & 81.35 $\rightarrow$ 84.59 & \dci{+3.41}{+0.56}{+6.27}\\
DPFR & 76.99 $\rightarrow$ 76.81 & 50.06 $\rightarrow$ 76.29 & \dci{+13.02}{$-$5.89}{+31.93}\\
\bottomrule
\end{tabular}
\end{table}

\subsection{Analysis of the learned representation}\label{sec:probe}
A supervised linear read-out, fitted on frozen stride-16 features with the annotations of the training images and evaluated on the validation images, measures how much gland information each encoder makes linearly accessible (\cref{tab:probe}). ImageNet features yield a gland-interior IoU of \ProbeGlaSIN\% on GlaS and \ProbeCRAGIN\% on CRAG, and the encoder of a BCP model trained with 1/8 of the labels reaches \ProbeGlaSBCP\% and \ProbeCRAGBCP\%. The \Method{} encoder, pretrained without labels, reaches \ProbeGlaSOurs\% and \ProbeCRAGOurs\%, the highest of the compact encoders. Contour IoU stays below 3\% for every stride-16 probe: a two-pixel contour cannot be resolved by a pointwise classifier on a stride-16 grid, so this readout characterises the interior information of each encoder. All probes share one draw of training crops, and each encoder receives the input normalisation it was trained with (\ref{app:details}). Batch-normalisation statistics alone carry almost none of the gain from priming: in a separate diagnostic with a ridge-regression probe on the same frozen features (\ref{app:details}), re-estimating the statistics of the ImageNet ResNet34 on H\&E training crops scaled to $[0,1]$, without any teacher, changed the mean IoU over the three classes only from 34.3\% to 34.7\% on GlaS and from 33.7\% to 33.6\% on CRAG.

In-domain I-JEPA \citep{assran2023ijepa}, pretrained on the same unlabelled images with an EMA target encoder, reaches a gland-interior IoU of \ProbeGlaSJTwo\% on GlaS and \ProbeCRAGJTwo\% on CRAG, below \Method{} on both datasets. After BCP training, the estimated test O.F1 difference between I-JEPA and ImageNet initialisation is \YJDVsINMean{} points \ci{\YJDVsINLo}{\YJDVsINHi}, and \Method{} minus I-JEPA is \YJDVsOursMean{} points \ci{\YJDVsOursLo}{\YJDVsOursHi} over eight paired runs. A difference of more than ten points in CRAG interior readout before task training can therefore coexist with similar detection scores after it. The two label-free recipes also differ in data pooling, number of updates, batch size, masking and predictors (\ref{app:details}).

What the teacher has learned from matters. Under the same probe, the frozen pathology teacher Phikon-v2 reaches \ProbeGlaSPhikon\% and \ProbeCRAGPhikon\% gland-interior IoU on GlaS and CRAG, whereas DINOv2-L, a natural-image model of the same ViT-L size, reaches 70.1\% and 68.8\%, 14.2 and 11.5 points lower and below the primed ResNet34 itself (\cref{tab:probe}).

\begin{table}[!t]
\centering
\caption{Validation class IoU (\%) of supervised linear probes on frozen stride-16 ResNet34 features. All probes use the annotations of every training image. Bold: highest per dataset and class.}
\label{tab:probe}
\setlength{\tabcolsep}{3pt}
\footnotesize
\begin{tabular}{@{}llccc@{}}
\toprule
Data & Frozen ResNet34 encoder & Interior & Contour & Background\\
\midrule
\multirow{4}{*}{GlaS} & ImageNet & \ProbeGlaSINT & \ProbeGlaSINCtT & \ProbeGlaSINBgT\\
& In-domain I-JEPA & \ProbeGlaSJTwoT & \ProbeGlaSJTwoCtT & \ProbeGlaSJTwoBgT\\
& BCP-trained (1/8 labels) & \ProbeGlaSBCPT & \best{\ProbeGlaSBCPCtT} & \ProbeGlaSBCPBgT\\
& \Method{} (label-free priming) & \best{\ProbeGlaSOursT} & \ProbeGlaSOursCtT & \ProbeGlaSOursBgT\\
\midrule
\multirow{4}{*}{CRAG} & ImageNet & \ProbeCRAGINT & \ProbeCRAGINCtT & \ProbeCRAGINBgT\\
& In-domain I-JEPA & \ProbeCRAGJTwoT & \ProbeCRAGJTwoCtT & \ProbeCRAGJTwoBgT\\
& BCP-trained (1/8 labels) & \ProbeCRAGBCPT & \ProbeCRAGBCPCtT & \ProbeCRAGBCPBgT\\
& \Method{} (label-free priming) & \best{\ProbeCRAGOursT} & \best{\ProbeCRAGOursCtT} & \best{\ProbeCRAGOursBgT}\\
\bottomrule
\end{tabular}
\par\smallskip\parbox{\linewidth}{\scriptsize Features: ResNet34 layer3, 256 dimensions.}
\end{table}

\subsection{Ablation studies}\label{sec:ablation}
\subsubsection{Masking and target scale}
\cref{tab:ablation} summarises the ablations on the validation set, where each row shares its annotated subsets and training runs with its reference row; rows 7 and 9 use their own validation-selected post-processing. All variants of foundation-feature prediction have a higher mean O.F1 than ImageNet initialisation: dense prediction without masking raises O.F1 by \RAblUnmMean{} points, single-scale masked prediction by \RAblStrideINMean{} points, and the full \Method{} by \RAblPreMean{} points \ci{\RAblPreLo}{\RAblPreHi}. Among the dataset-specific recipes, the full design has the highest mean validation object F1. Full minus dense prediction is \RAblMaskMean{} points \ci{\RAblMaskLo}{\RAblMaskHi}, and the stride-16-only variant differs from the full design by \RAblStrideMean{} points \ci{\RAblStrideLo}{\RAblStrideHi}; on the test set over runs 1--4, masked minus dense prediction is \TestDMaskMean{} points \ci{\TestDMaskLo}{\TestDMaskHi}. The gain therefore comes mainly from predicting foundation-model features; masking and the stride-32 target each change mean O.F1 by less than half a point, with intervals that include zero.

\subsubsection{Foundation model during semi-supervised training}
To examine whether the teacher should remain present during task training, we added the feature-prediction loss as an auxiliary term to BCP. On top of \Method{}, the auxiliary loss changes validation O.F1 by \RAblAuxPreMean{} points \ci{\RAblAuxPreLo}{\RAblAuxPreHi}, and on an ImageNet-initialised student by \RAblAuxINMean{} points \ci{\RAblAuxINLo}{\RAblAuxINHi}. Both intervals include zero, while keeping the teacher during task training adds a foundation-model forward pass at every training step.

\subsubsection{Pretraining seed, shared encoders and label fraction}
Across three stage-1 seeds, the gain over ImageNet initialisation ranges from \RAblSeedGainMin{} to \RAblSeedGainMax{} points (mean \RAblSeedGainMean{}). On the test sets, where all three seeds were carried through BCP for runs 1--8, the gain averaged over the two datasets is $+$0.42, $+$0.42 and $+$0.44 points (\cref{tab:seeds}), and resampling seeds and runs jointly gives $+$0.43 [$-$0.44, $+$1.33], matching the single-seed estimate for these runs. The per-dataset gains vary more with the seed ($-$0.42 to $+$0.22 points on GlaS, $+$0.62 to $+$1.30 on CRAG), but within the run-level intervals, so the uncertainty of the primary result comes mainly from the stage-2 runs, which the 16-run analysis resamples, rather than from pretraining. A single encoder pretrained on the pooled GlaS and CRAG images improves on ImageNet initialisation by \MOneVsINMean{} points \ci{\MOneVsINLo}{\MOneVsINHi}, and by \MOneVsINCRAGMean{} points \ci{\MOneVsINCRAGLo}{\MOneVsINCRAGHi} on CRAG, and differs from the dataset-specific encoders by \RAblSharedMean{} points \ci{\RAblSharedLo}{\RAblSharedHi}, so one pretraining run can serve both datasets. With 1/4 of the images annotated, the existing four-pair validation estimate of the improvement of BCP is \RKQFourMean{} points \ci{\RKQFourLo}{\RKQFourHi}, and under annotated-only training it raises CRAG O.F1 from \RKRFSBaseCRAG\% to \RKRFSOursCRAG\% while GlaS O.F1 changes from \RKRFSBaseGlaS\% to \RKRFSOursGlaS\% (\cref{tab:generality}).

\begin{table*}[!tbp]
\centering
\caption{Validation object F1 (\%) of priming variants, task-time feature prediction and pretraining seeds (1/8 labelled). $\Delta$: paired difference from the reference row, averaged over GlaS and CRAG [95\% CI].}
\label{tab:ablation}
\small
\setlength{\tabcolsep}{4pt}
\begin{tabular*}{\textwidth}{@{}r@{\hspace{6pt}}l@{\extracolsep{\fill}\hspace{8pt}}cccc@{}}
\toprule
& Variant & Ref. & GlaS & CRAG & $\Delta$ [95\% CI]\\
\midrule
\multicolumn{6}{@{}l}{\emph{Stage-1 design (16 runs)}}\\
1 & ImageNet initialisation & -- & \RValYZeroGlaS & \RValYZeroCRAG & --\\
2 & \Method{} (masked, strides 16+32) & 1 & \RValGOneGlaS & \RValGOneCRAG & \dci{\RAblPreMean}{\RAblPreLo}{\RAblPreHi}\\
3 & Dense prediction (no masking) & 1 & \RValGTwoGlaS & \RValGTwoCRAG & \dci{\RAblUnmMean}{\RAblUnmLo}{\RAblUnmHi}\\
& \quad masking (row 2 $-$ row 3) & 3 & & & \dci{\RAblMaskMean}{\RAblMaskLo}{\RAblMaskHi}\\
4 & Stride-16 target only & 2 & \RValNSixteenGlaS & \RValNSixteenCRAG & \dci{\RAblStrideMean}{\RAblStrideLo}{\RAblStrideHi}\\
5 & Shared encoder (both datasets) & 2 & \RValMOneGlaS & \RValMOneCRAG & \dci{\RAblSharedMean}{\RAblSharedLo}{\RAblSharedHi}\\
\midrule
\multicolumn{6}{@{}l}{\emph{Teacher during task training (runs 1--8)}}\\
6 & ImageNet initialisation & -- & \RValYZeroEGlaS & \RValYZeroECRAG & --\\
7 & ImageNet + aux.\ loss & 6 & \RValFTwoGlaS & \RValFTwoCRAG & \dci{\RAblAuxINMean}{\RAblAuxINLo}{\RAblAuxINHi}\\
8 & \Method{} & 6 & \RValGOneEGlaS & \RValGOneECRAG & \dci{\RAblPreEMean}{\RAblPreELo}{\RAblPreEHi}\\
9 & \Method{} + aux.\ loss & 8 & \RValGThreeGlaS & \RValGThreeCRAG & \dci{\RAblAuxPreMean}{\RAblAuxPreLo}{\RAblAuxPreHi}\\
\midrule
\multicolumn{6}{@{}l}{\emph{Stage-1 seed (runs 1--8)}}\\
10 & \Method{}, pretraining seed 2 & 6 & \RValGOneSTwoGlaS & \RValGOneSTwoCRAG & \dci{\RAblSeedTwoMean}{\RAblSeedTwoLo}{\RAblSeedTwoHi}\\
11 & \Method{}, pretraining seed 3 & 6 & \RValGOneSThreeGlaS & \RValGOneSThreeCRAG & \dci{\RAblSeedThreeMean}{\RAblSeedThreeLo}{\RAblSeedThreeHi}\\
\bottomrule
\end{tabular*}

\smallskip
\parbox{\textwidth}{\footnotesize Aux.\ loss: stride-16 Phikon-v2 feature prediction on the BCP mixtures during stage~2 (\ref{app:details}); rows 7 and 9 used their own validation-selected post-processing rules.}
\end{table*}

\begin{table*}[!tbp]
\centering
\caption{Test O.F1 gain of \Method{} over ImageNet initialisation for three stage-1 pretraining seeds (BCP, framework schedule, 1/8 labelled, runs 1--8; each seed paired with the same ImageNet-initialised runs). $\Delta$: \Method{} minus ImageNet [95\% CI]. Seed 7001 is the encoder used throughout the paper.}
\label{tab:seeds}
\setlength{\tabcolsep}{4pt}
\small
\begin{tabular}{@{}lccc@{}}
\toprule
Stage-1 seed & GlaS $\Delta$ & CRAG $\Delta$ & Mean of datasets $\Delta$\\
\midrule
7001 (paper) & $+$0.17 [$-$1.47, $+$1.81] & $+$0.67 [$-$0.15, $+$1.48] & $+$0.42 [$-$0.62, $+$1.46]\\
7002         & $+$0.22 [$-$1.22, $+$1.65] & $+$0.62 [$-$1.32, $+$2.55] & $+$0.42 [$-$0.91, $+$1.74]\\
7003         & $-$0.42 [$-$1.87, $+$1.02] & $+$1.30 [$-$0.09, $+$2.69] & $+$0.44 [$-$0.83, $+$1.70]\\
\midrule
\multicolumn{3}{@{}l}{Seeds and runs resampled jointly (3 seeds $\times$ 8 runs)} & $+$0.43 [$-$0.44, $+$1.33]\\
\bottomrule
\end{tabular}
\end{table*}

\begin{table*}[!t]
\centering
\caption{Validation object F1 (\%) of BCP with 1/4 labelled data and of labelled-only training with 1/8. Arrows: ImageNet $\rightarrow$ \Method{}; $\Delta$: mean paired change over four runs [95\% CI].}
\label{tab:generality}
\setlength{\tabcolsep}{12.4pt}
\footnotesize
\begin{tabular}{@{}lllc@{}}
\toprule
Annotated, stage 2 & GlaS & CRAG & $\Delta$ [95\% CI]\\
\midrule
1/4, BCP & \RKQFourBaseGlaS{} $\rightarrow$ \RKQFourOursGlaS & \RKQFourBaseCRAG{} $\rightarrow$ \RKQFourOursCRAG & \dci{\RKQFourMean}{\RKQFourLo}{\RKQFourHi}\\
1/8, annot.\ only & \RKRFSBaseGlaS{} $\rightarrow$ \RKRFSOursGlaS & \RKRFSBaseCRAG{} $\rightarrow$ \RKRFSOursCRAG & \dci{\RKRFSMean}{\RKRFSLo}{\RKRFSHi}\\
\bottomrule
\end{tabular}
\end{table*}

\subsection{Instance post-processing and error analysis}\label{sec:postproc}
Instance post-processing has a strong influence on CRAG. On identical test probability maps, replacing DPFR's released post-processing with the selected watershed increases O.F1 by \TestDecEffOursMean{} points for \Method{} and by \TestDecEffBaseMean{} points for ImageNet initialisation, and the improvement from pretraining holds under both post-processing procedures (\CellDCRAGReleasedRelMean{} and \CellDCRAGChosenRelMean{} points). Comparisons between semi-supervised methods consequently require shared post-processing, and all re-trained methods in \cref{tab:published} use the same procedure. The CRAG validation maps of \Method{} show what each step trades. With the released rule, mean O.F1 is \OpOursRelF\%; raising the minimum area from 20 to 2400 pixels lifts it to \OpOursAreaF\% (\NDecOursAreaEffMean{} points, \ci{\NDecOursAreaEffLo}{\NDecOursAreaEffHi}) by cutting false positives from \OpOursRelFP{} to \OpOursAreaFP{}, but also removes small true glands, so missed glands rise from \OpOursRelFN{} to \OpOursAreaFN{}. The watershed at the same minimum area recovers part of these (\OpOursWSFN{} missed, \OpOursWSFP{} false positives) and reaches \OpOursWSF\% (\NDecOursWSEffMean{} points, \ci{\NDecOursWSEffLo}{\NDecOursWSEffHi}); counts are totals over the 16 runs on the same 26 validation images, and the ImageNet-initialised arm follows the same pattern (\OpBaseRelF\%, \OpBaseAreaF\% and \OpBaseWSF\%).

\begin{figure*}[!tp]
\centering\includegraphics[width=\textwidth]{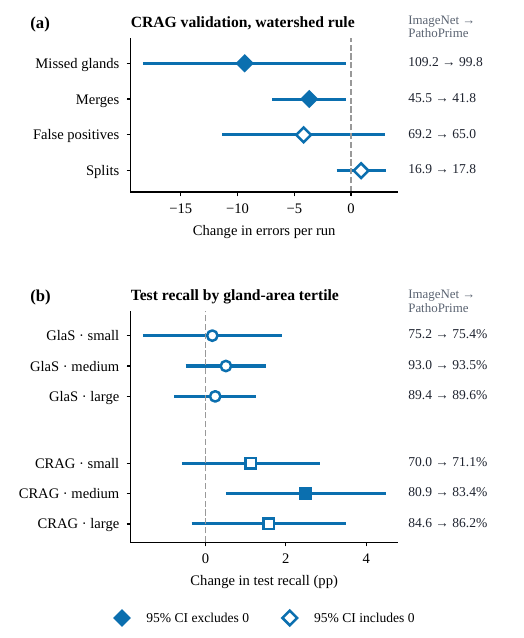}
\caption{With the watershed fixed, priming reduces missed glands and merge events on CRAG validation images (a). (b)~Paired change in test recall by reference-gland size tertile. Bars: 95\% CIs; filled: CI excluding zero.}
\label{fig:errors}
\end{figure*}

\begin{figure*}[!tbp]
\centering\includegraphics[width=\textwidth]{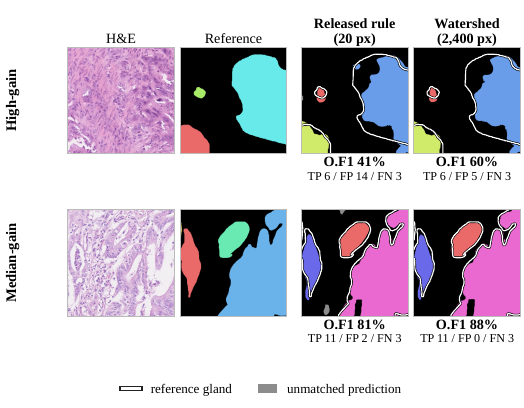}
\caption{Post-processing changes gland detections on the same CRAG validation probability maps. Released rule: minimum area 20 pixels; watershed: 2400 pixels. Scores refer to whole images; grey: unmatched predictions.}
\label{fig:decoder}
\end{figure*}

With post-processing fixed, priming changes which errors the segmenter makes (\cref{fig:errors}a). A prediction and a reference gland are linked when they share at least four pixels and at least 10\% of the smaller object's area; a merge is a prediction linked to two or more reference glands and a split a reference gland linked to two or more predictions, and both can coexist with detection errors. On the CRAG validation images under the watershed rule, \Method{} misses \ErrFNPct\% fewer glands than ImageNet initialisation (\ErrFNBase{} to \ErrFNOurs{} per run; paired difference \ErrFND{}, \ci{\ErrFNLo}{\ErrFNHi}) and produces fewer merge events (\ErrMergeBase{} to \ErrMergeOurs{} per run; \ErrMergeD{}, \ci{\ErrMergeLo}{\ErrMergeHi}); the estimated changes in false positives and splits are \ErrFPD{} \ci{\ErrFPLo}{\ErrFPHi} and \ErrSplitD{} \ci{\ErrSplitLo}{\ErrSplitHi}. In an exploratory stratification of test recall by tertile of reference-gland area (cut points \TertGlaSA{} and \TertGlaSB{} pixels on GlaS, \TertCRAGA{} and \TertCRAGB{} on CRAG), with a reference gland counted as detected when a prediction covers at least half of its area (the released evaluation rule), the mean recall of \Method{} is higher in every tertile (\cref{fig:errors}b); the interval excludes zero for medium-sized CRAG glands, from \RRCRAGMedBase\% to \RRCRAGMedOurs\% (\RRCRAGMedDelta{} points, \ci{\RRCRAGMedLo}{\RRCRAGMedHi}), and includes zero in the other five tertiles. \cref{fig:decoder} illustrates the two post-processing rules on identical CRAG probability maps. The gain does not hinge on the chosen operating point (\cref{tab:ppsens}). On CRAG, across 24 rules that vary the minimum area and marker threshold of the watershed and the minimum area of the released rule, the mean gain ranges from $+$0.67 to $+$2.09 points and its interval excludes zero under 21; it is larger at small minimum areas (about $+$2 points) than at the validation-selected rule ($+$1.31), so the selected rule is not the one most favourable to \Method{}. On GlaS the mean gain is positive at every minimum area of the released rule ($+$0.07 to $+$0.51), largest at the selected setting, and positive under 31 of the 49 rules of the validation grid; as for GlaS as a whole, every interval includes zero.

\subsection{Transfer across datasets}\label{sec:cross}
To test how the primed segmenters behave on the other cohort, the 16 paired models trained on each dataset were applied without adaptation to the test set of the other dataset, with the tiling, test-time augmentation and post-processing of the target dataset. Models trained on CRAG reach \XCtoGBase\% O.F1 on GlaS with ImageNet initialisation and \XCtoGOurs\% with \Method{} (paired \XCtoGD{} points, \ci{\XCtoGLo}{\XCtoGHi}); models trained on GlaS reach \XGtoCBase\% and \XGtoCOurs\% on CRAG (\XGtoCD{} points, \ci{\XGtoCLo}{\XGtoCHi}). Both initialisations lose about 30 points relative to in-dataset testing, and the mean paired difference over the two directions is \XBothDFMean{} points \ci{\XBothDFLo}{\XBothDFHi}.

\section{Discussion}
\label{sec:discussion}

This study tested a simple conceptual chain: if the knowledge of a pathology foundation model is placed in a compact encoder before semi-supervised training, the encoder should separate gland interiors from their surroundings better, the early pseudo-labels should be cleaner, and the instances recovered by post-processing should contain fewer missed and merged glands. The results support the first link strongly, the last link on CRAG, and the middle link only indirectly. Where the chain weakens is as informative as where it holds, and the discussion below is organised around both.

\subsection{Where and how foundation-model knowledge should enter}

A pathology foundation model can contribute to a semi-supervised segmenter at inference, during task training or before it (\cref{fig:overview}a). Entering before task training, it gave the compact encoder the highest gland-interior probe IoU among the compact encoders on both datasets (\cref{tab:probe}), whereas supplying the same features again during task training gave no clear additional benefit: the auxiliary loss on top of \Method{} changed validation O.F1 by \RAblAuxPreMean{} points \ci{\RAblAuxPreLo}{\RAblAuxPreHi} (\cref{tab:ablation}, row 9), and dense distillation into an ImageNet-initialised BCP lowered it by \RegFOneDistillAbs{} points (\ref{app:details}). This sits uneasily with recent work that keeps a foundation model in the training loop and reports gains from doing so \citep{huang2025learnable,zhang2025semisam+,lu2025uncol}. The difference is probably one of what the teacher supplies. KnowSAM and SemiSAM+ transfer \emph{predictions}, masks or pseudo-labels that act directly on the segmentation objective, whereas our auxiliary term transferred \emph{features} that the segmentation loss must still learn to exploit and that compete with it for the same encoder capacity. Once the encoder has been primed, a feature-level target largely asks it to retain what it already holds, so a null effect is what one would expect. The drop observed for dense distillation into an ImageNet student rests on four runs and should be read cautiously, but it is consistent with the view that feature-level guidance is better delivered before the task objective takes over than alongside it.

The ablations point in the same direction regarding the transfer objective itself. Every variant of foundation-feature prediction improved on ImageNet initialisation, yet the contrasts for masking and for the coarse target alone had intervals that include zero (\cref{tab:ablation}). This agrees more closely with feature distillation \citep{wei2022contrastive}, which reaches strong results without masking, than with MaskDistill \citep{peng2022unified} and MILAN \citep{hou2022milan}, which treat masking as central. A plausible reason is architectural: a ResNet34 student has a strong local inductive bias and limited capacity, so the added burden of predicting hidden content matters less than matching what a far larger teacher sees. The choice of teacher, rather than the masking, appears to be the main ingredient at this scale: under the same linear probe, a natural-image DINOv2-L of the same size encodes gland interiors 14.2 and 11.5 points less well than Phikon-v2 on GlaS and CRAG, and less well than the primed ResNet34 itself (\cref{sec:probe}). Whether priming from such a teacher also yields a smaller segmentation gain remains to be tested.

\subsection{Representation, pseudo-labels and the conditions under which priming helps}

The probe results agree with the evidence that in-domain pretraining yields more useful histology features than ImageNet \citep{ciga2022self,kang2023benchmarking,schirris2022deepsmile}, and they add a measure aimed at what gland segmentation depends on: a label-free encoder that exceeds the encoder of a BCP model trained with one eighth of the labels. The I-JEPA comparison, however, complicates any simple reading. On CRAG, \Method{} and in-domain I-JEPA reached \ProbeCRAGOurs\% and \ProbeCRAGJTwo\% interior IoU before task training, yet after BCP training their difference in CRAG test O.F1 was \YJDVsOursCRAGMean{} points \ci{\YJDVsOursCRAGLo}{\YJDVsOursCRAGHi}. A gap of more than ten points in readout thus coexists with no detectable difference in detection. This dissociation echoes \citet{kataria2023pretrain}, who found the advantage of histopathology-specific weights for gland and cell segmentation to depend on task and training-set size, and the wider observation that representation quality before fine-tuning is an imperfect guide to performance after it \citep{he2019rethinking,raghu2019transfusion}. Interior readout measures what the encoder brings to task training; detection depends on how much of it survives. Relative to ImageNet initialisation, the advantage that survives training is clearest on CRAG.

The training dynamics offer a clue to how the surviving advantage operates. The two initialisations converged by the end of the labelled warm-up, as \citet{he2019rethinking} would predict, but separated again once unlabelled crops entered training (\cref{fig:convergence}). Because mean-teacher pseudo-labels come from an EMA of the student itself \citep{tarvainen2017mean,bai2023bcp}, small differences in what the model gets right on unlabelled tissue can compound rather than wash out, so the primed representation may matter less as a starting point for supervised learning than as a better source of pseudo-labels. Two further patterns are consistent with this reading. First, the learners that benefited most from priming were those whose ImageNet-initialised training was weakest or least stable: priming raised the test O.F1 of URPC by 3.83 points and of EVIL by 3.41 points and removed the training failures of DPFR on CRAG (\cref{sec:dropin}), whereas BCP, which already aligns labelled and unlabelled distributions by design, gained \TestDMeanAbs{} points. Second, the gain was clear on CRAG and within run-to-run variation on GlaS. CRAG contains larger images with more touching glands from a more heterogeneous set of slides \citep{graham2019mild}, its ImageNet probe readout was ten points lower, and the watershed separates touching glands using the very interior probability that priming improves; on GlaS, ImageNet-initialised BCP already reaches \TestBaseGlaSFMean\% test O.F1, leaving less room for any initialisation to improve detection. Consequently, these observations suggest that the value of a better initialisation is not fixed but depends on the fragility of the semi-supervised procedure and on how often glands touch, a finding that is, to our knowledge, new for gland segmentation. Pseudo-label quality was not measured directly, however, and the mechanism therefore remains a well-supported hypothesis rather than a demonstrated one.

\subsection{Post-processing and the comparability of results}

One finding concerns the field more than the method. On identical CRAG probability maps, replacing the released post-processing of DPFR with the validation-selected watershed changed O.F1 by more than ten points for both initialisations, roughly an order of magnitude more than the effect of priming (\cref{sec:postproc}). Our re-trained supervised-only and BCP baselines also scored well above the values reported for them by \citet{yu2026dpfr}, while our re-training of DPFR fell well below its published result. Such discrepancies need not reflect error on either side, but they imply that much apparent progress in semi-supervised gland segmentation may be hard to attribute to the methods themselves, a concern that echoes \citet{bouthillier2021accounting} on pipeline variance and \citet{maier2024metrics} on matching metrics to the task. The same analysis exposes a clinically relevant trade-off: raising the minimum object area removed many false positives but also discarded small true glands, and recall was lowest for the smallest glands in both datasets (\cref{fig:errors}b). Tangentially sectioned, budding and small infiltrative glands can carry diagnostic weight \citep{fleming2012colorectal}, and the lenient GlaS object metrics \citep{sirinukunwattana2017gland} are not designed to reveal a pipeline that maximises object F1 partly by ignoring them, which metrics that penalise merges and splits more directly would expose \citep{kumar2017dataset,kirillov2019panoptic}.

\subsection{Teacher reference and deployment cost}
\label{sec:cost}

A linear probe on frozen Phikon-v2 features reaches a gland-interior IoU of \ProbeGlaSPhikon\% on GlaS and \ProbeCRAGPhikon\% on CRAG, only \ProbeGlaSGapPhikon{} and \ProbeCRAGGapPhikon{} points above \Method{}, whose layer3 features have a quarter of the teacher's dimensions. A segmentation head trained with BCP on the frozen Phikon-v2 (\ref{app:details}) reached \PHGlaSF\% test O.F1 on GlaS and \PHCRAGF\% on CRAG over runs 1--8, a paired advantage of \PHDVsOursMeanAbs{} points \ci{\PHAdvOursLo}{\PHAdvOursHi} over \Method{} and \PHDVsBaseMeanAbs{} points \ci{\PHAdvBaseLo}{\PHAdvBaseHi} over ImageNet initialisation. It does so, however, by keeping the teacher at inference: Phikon-v2 with its head has \PHTotalParams M parameters and \PHTotalGMACs{} GMACs per $448\times448$ tile, whereas the deployed CE-Net has \EffParams M parameters and \EffMACs{} GMACs per $512\times512$ tile, \ParamRatio{} times fewer parameters and \MacPerPixelRatio{} times fewer operations per pixel. With eight-view tiled test-time augmentation on one RTX~4090, the CE-Net needs \EffGlasTTA~s per GlaS image and \EffCragTTA~s per CRAG image in 32-bit precision, against \PHGlaSSec~s and \PHCRAGSec~s for the Phikon-v2 network in bfloat16, a comparison that if anything favours the larger network. Priming therefore recovers part of the foundation model's advantage, as approaches that deploy the foundation encoder directly would lead one to expect \citep{horst2024cellvit,thai2026unisemalign}, at a one-off cost of about 1.5~h per dataset and none thereafter. For a pipeline run on a few hundred images the remaining gap may be worth paying for; for a laboratory processing every tile of every slide, a ten-fold difference in parameters translates directly into hardware, energy and turnaround time. General-purpose pathology distillation \citep{filiot2025distilling,grashei2026pathryoshka} addresses the same pressure by shrinking the foundation model itself, and the two approaches are complementary, since a distilled encoder could serve as the teacher for priming.

\subsection{Cohort shift}

Segmenters trained on one dataset lost about 30 points of object F1 on the other (\cref{sec:cross}), and the paired difference between initialisations under this shift was \XBothDFMean{} points \ci{\XBothDFLo}{\XBothDFHi}. Whatever robustness across sites pathology foundation models offer \citep{chen2024towards,vorontsov2024foundation}, it does not automatically survive transfer into a compact encoder followed by fine-tuning on a single small cohort, a concern the literature on stain variation anticipated \citep{tellez2019quantifying}. These models were not re-primed on target tissue, however, and that is the more promising use of the method: stage~1 reads no annotations, takes about 1.5~h, and a single encoder primed on the pooled images of both datasets already improved on ImageNet initialisation (\cref{tab:ablation}, row 5).

\subsection{Implications for theory, practice and research policy}

For theory, the results refine how initialisation should be understood in semi-supervised segmentation. The transfer literature has tended to evaluate initialisation by convergence speed or final accuracy under full supervision \citep{he2019rethinking,raghu2019transfusion}; in the semi-supervised setting its effect appears to run partly through the pseudo-labels, so that the representation becomes part of the supervision signal rather than something that merely precedes it. The dissociation between probe readout and detection also cautions against treating frozen-feature probes, a staple of foundation-model evaluation, as a proxy for downstream benefit. For practice, a pathology foundation model can help a group that cannot afford to deploy one, because the one-off cost is small, the deployed network is unchanged and the procedure applies unchanged to several semi-supervised learners. The gains are modest, however, and priming should be regarded as an inexpensive addition rather than a substitute for careful annotation and validation; equally, the instance decoding rule should be treated, selected and reported as part of the model, or comparisons of networks become comparisons of post-processing. For research policy, in the sense of how the community runs its benchmarks, the gap between published and re-trained results argues for releasing training and evaluation code including post-processing, reporting results over multiple runs with explicit uncertainty, comparing methods under a shared decoding rule and adding metrics that penalise merged and split glands \citep{bouthillier2021accounting,maier2024metrics}. None of these norms is new in principle, but they are not yet routine in semi-supervised gland segmentation, and the size of the post-processing effect suggests that the field's leaderboard is less stable than it appears.

\subsection{Limitations and Future Work}

Several limitations constrain these conclusions, and some may have shaped the findings in specific directions. The data are limited to two colorectal datasets, one foundation model and one compact architecture. GlaS shares patients between training and test sets and CRAG provides no patient identifiers, so performance on unseen patients and sites remains untested; patient overlap may inflate absolute scores on GlaS, although it affects both initialisations equally and should not by itself bias the paired difference. Because GlaS results were not separated into its benign-dominated and malignant-dominated test subsets nor stratified by grade, the study cannot say whether priming helps most where gland architecture is most disturbed, and with single-annotator references, differences of about one point in object F1 may lie within inter-observer variability. The protocol also carries a risk of optimistic selection: the post-processing family and the earliest epoch eligible for checkpoint selection were informed by earlier evaluations of copy-paste models on the test sets (Appendix A). The same choices applied to both initialisations and the gain was larger in runs trained after all choices were fixed, but only fully nested validation would remove the doubt. The primary analysis held one pretrained encoder per dataset fixed; on runs 1--8, two further stage-1 seeds left the test gain averaged over datasets essentially unchanged (\cref{tab:seeds}), although these seeds were not carried through runs 9-16. The comparisons with other learners rest on four runs each, and our failure to reproduce DPFR weakens the ranking in \cref{tab:published}, although the paired analysis of BCP does not depend on it. Most importantly for interpretation, the study does not fully separate the semantic content of the foundation model from simpler adaptation to target tissue. Stage~1 exposes the encoder to in-domain crops and re-estimates its batch-normalisation statistics, and such re-estimation alone can recover much of the gain from domain adaptation \citep{li2018adaptive}; the I-JEPA result, similar detection without any foundation model, is compatible with a substantial role for in-domain adaptation as such. Finally, the evaluation relies on object metrics that tolerate some merges, and the label fractions studied were one eighth on test and one quarter on validation only.


The findings suggest a clear order of next steps. The most direct is to measure the proposed mechanism by comparing the pseudo-labels of primed and ImageNet-initialised teachers at matched checkpoints against held-out annotations, which would show whether the gain operates through pseudo-label quality as the training curves and the dependence on the learner suggest. The attribution question should then be settled with three controls run under the same objective: batch-normalisation re-estimation on target crops without any teacher, a compute-matched in-domain self-supervised encoder, and a natural-image teacher of comparable size such as a DINOv2 model \citep{oquab2023dinov2}. The most practically valuable experiment is to prime on unlabelled tissue from a new site and measure how many target annotations are saved relative to ImageNet initialisation, ideally on an external, patient-separated cohort. Evaluation should move closer to clinical relevance by reporting GlaS Test~A and Test~B separately, stratifying by grade and gland size, adding the aggregated Jaccard index and panoptic quality, and reporting Hausdorff distances in physical units, so that gains in malignant, touching and small glands become visible. The teacher and student should both be varied, testing other pathology foundation models \citep{chen2024towards,vorontsov2024foundation}, distilled pathology encoders \citep{filiot2025distilling} and compact segmenters with explicit instance heads such as distance maps \citep{graham2019hover}, which may exploit an improved interior representation better than watershed decoding. The label-efficiency curve should be traced on the test sets from very few labels to full supervision to establish where the effect of priming disappears. Throughout, code, splits, stage-1 checkpoints and post-processing configurations should be released, decoding rules selected by nested validation, and comparisons reported over multiple stage-1 and stage-2 seeds. Pursued together, these steps would turn the present evidence, that priming helps a compact gland segmenter modestly and most clearly on the harder cohort, into an account of why it helps, for which tissues and learners, and at what annotation budget.

\section{Conclusion}
\label{sec:conclusion}

This study asked whether the knowledge of a pathology foundation model can be transferred once, before semi-supervised training, into the compact encoder that a gland segmenter deploys. \Method{} achieves this without reading any annotation: an ImageNet-initialised ResNet34 learns to predict the spatial features of a frozen Phikon-v2 from masked views, after which the foundation model is discarded, leaving the deployed CE-Net unchanged. Priming made gland interiors more accessible in the frozen encoder and, with few annotated images, improved the object-level detection of BCP, most clearly on the crowded CRAG tissue, where fewer glands were missed or merged; the benefit also extended to other semi-supervised learners. These findings identify the starting representation as a separate and inexpensive lever in semi-supervised segmentation, one that appears to act through the pseudo-labels, and show that pathology foundation models can benefit compact segmenters without being kept in training or inference. However, the gain on GlaS lay within run-to-run variation, in-domain self-supervision reached similar detection, and instance post-processing influenced results far more than initialisation did. Future work should therefore test external, patient-separated cohorts with merge-sensitive metrics, separate semantic transfer from adaptation to target tissue, and measure pseudo-label quality directly. Because priming is label-free and inexpensive, a segmenter could be re-primed on each new cohort before any annotation is spent, opening a path towards continual learning in computational pathology.

\section*{CRediT authorship contribution statement}
\textbf{Zahid Ullah:} Conceptualization, Methodology, Software, Formal analysis, Investigation, Data curation, Writing - original draft, Writing - review \& editing. \textbf{Saeed Ahmad:} Conceptualization, Methodology, Software, Formal analysis, Investigation, Data curation, Writing - original draft, Writing - review \& editing. \textbf{Jihie Kim:} Formal analysis, Investigation, Supervision, Funding acquisition, Project administration, Project management.

\section*{Declaration of Competing Interests}
The authors declare that they have no known competing financial interests or personal relationships that could have appeared to influence the work reported in this paper.

\section*{Declaration of Generative AI and AI-assisted technologies in the writing process}
During the preparation of this manuscript, the authors used ChatGPT for language enhancement and to augment the manuscript’s fluency. After using this tool/service, the authors reviewed and edited the content as needed and take full responsibility for the content of the published article.

\section*{Data avalailability}
The used datasets are publicly available.

\section*{Acknowledgment}
{This work was supported by the Dongguk University Research Fund of 2026.
This research was supported by the MSIT(Ministry of Science and ICT), Korea, under the ITRC(Information Technology Research Center) support program(IITP-2026-RS-2020-II201789), and the Artificial Intelligence Convergence Innovation Human Resources Development(IITP-2026-RS-2023-00254592) supervised by the IITP(Institute for Information \& Communications Technology Planning \& Evaluation).}

\bibliographystyle{cas-model2-names}
\bibliography{cas-refs.bib}

\appendix
\section{Appendix. Model selection and evaluation protocol}\label{app:selection}
The post-processing family and the earliest epoch eligible for checkpoint selection were informed by earlier evaluations of copy-paste models on the GlaS and CRAG test sets. The stage-1 configuration and the post-processing rules were selected on validation runs 1--8, using pooled object F1 under the GlaS matching rule \citep{sirinukunwattana2017gland}. Eight further paired runs with new annotated subsets were then trained with all choices fixed, and the primary comparison uses all 16 pairs; test results for the first eight ImageNet-initialised runs had been evaluated previously. The pooled-encoder variant (\cref{tab:ablation}, row 5) was evaluated on validation only. The re-trained methods and the native-schedule comparison were each evaluated once on the test sets with post-processing and checkpoint rules fixed beforehand; on validation, the native-schedule difference was $+0.33$ points \ci{-0.63}{+1.29}. The in-domain I-JEPA comparison and the frozen Phikon-v2 reference were evaluated on the test sets after the primary analysis. Because the publication of DPFR specifies a ResNet101 encoder, its released code was also trained with ResNet101 following the published recipe over runs 1--4, reaching \pmt{75.99}{5.07}\% O.F1 on GlaS and \pmt{53.01}{12.19}\% on CRAG on the test sets. For the Phikon-v2 reference, the head normalisation, augmentation and training schedule were selected on validation. \Cref{tab:reported} reproduces the values reported in Table~1 of \citet{yu2026dpfr}; the text of that study specifies CE-Net with a ResNet101 encoder, while its parameter table lists 29.01M--30.00M parameters, and its training schedule and test-time post-processing differ from ours. 

No trained DPFR checkpoint has been released, and the public repository does not include the configuration file, the backbone constructor or the weight-map generator used in the paper. We completed these parts in two independent reconstructions: the published recipe with a ResNet101 encoder, reported above, and the released code on the CE-Net ResNet34 used by all re-trained methods, which reached 76.99\% and 50.06\% O.F1 on GlaS and CRAG, with two of four CRAG runs failing to converge (\cref{tab:published}). Neither reconstruction reached the values reported by \citet{yu2026dpfr}, which are reproduced unchanged in \cref{tab:reported}. The paired comparison of \Method{} with ImageNet initialisation (\cref{tab:main}) does not depend on either result.

\section{Additional details}\label{app:details}

\paragraph{Stage-1 predictors} Each predictor concatenates the encoder features with the hidden fraction of each cell and a 16-channel two-dimensional sine--cosine position code, and applies a $3\times3$ convolution to 512 channels, GELU, a depth-wise $3\times3$ convolution, a $1\times1$ convolution, GELU and a $1\times1$ projection to 1024 channels (2.1M and 3.2M parameters for strides 16 and 32). The schedule uses 500 warm-up steps followed by cosine decay, weight decay 0.05, gradient-norm clipping at 3 and bfloat16 arithmetic; batch-normalisation statistics are re-estimated on 100 batches of unmasked crops.

\paragraph{Non-collapse check} On validation crops, the stride-16 masked loss of each pretrained encoder had to fall below that of a constant predictor equal to the batch-mean target, and the layer4 features had to vary across samples (standard deviation above 0.001). The masked losses were \PreGlaSLoss{} and \PreCRAGLoss{}, against \PreGlaSBase{} and \PreCRAGBase{} for the constant predictor, on GlaS and CRAG.

\begin{table*}[!tbp]
\centering
\caption{GlaS and CRAG test results reproduced from Table~1 of \citet{yu2026dpfr} (1/8 labelled; FS: all labels), with uncertainty as reported there.}
\label{tab:reported}
\small
\setlength{\tabcolsep}{4pt}
\begin{tabular*}{\textwidth}{@{\extracolsep{\fill}}lcccccc@{}}
\toprule
& \multicolumn{3}{c}{GlaS} & \multicolumn{3}{c}{CRAG}\\
\cmidrule(lr){2-4}\cmidrule(l){5-7}
Method & O.F1 (\%) & O.Dice (\%) & O.HD & O.F1 (\%) & O.Dice (\%) & O.HD\\
\midrule
RFS \citep{gu2019net}          & \pmt{78.11}{0.98} & \pmt{80.13}{0.93} & \pmt{119.53}{3.75} & \pmt{63.01}{1.21} & \pmt{64.13}{1.19} & \pmt{388.52}{4.37}\\
URPC \citep{luo2021urpc}         & \pmt{82.77}{0.83} & \pmt{82.45}{0.76} & \pmt{93.84}{3.33}  & \pmt{69.06}{1.07} & \pmt{71.99}{0.93} & \pmt{289.64}{4.13}\\
BCP \citep{bai2023bcp}           & \pmt{83.02}{0.81} & \pmt{83.28}{0.72} & \pmt{87.71}{3.12}  & \pmt{71.97}{1.03} & \pmt{73.68}{0.87} & \pmt{272.37}{4.08}\\
CAT \citep{wang2023cat}          & \pmt{83.41}{0.68} & \pmt{83.85}{0.69} & \pmt{85.93}{3.00}  & \pmt{73.55}{1.01} & \pmt{74.58}{0.95} & \pmt{253.03}{3.96}\\
EVIL \citep{chen2024evidence}        & \pmt{83.15}{0.78} & \pmt{83.21}{0.73} & \pmt{89.93}{3.60}  & \pmt{73.82}{0.95} & \pmt{75.24}{0.84} & \pmt{254.81}{3.79}\\
CDMA+ \citep{zhong2024semi}  & \pmt{84.42}{1.22} & \pmt{85.28}{1.02} & \pmt{80.58}{2.64}  & \pmt{76.89}{1.04} & \pmt{78.97}{0.99} & \pmt{218.67}{3.48}\\
ILECGJL \citep{wang2024incomplete}  & \pmt{83.58}{0.75} & \pmt{83.63}{0.55} & \pmt{84.93}{2.56}  & \pmt{73.47}{0.89} & \pmt{75.99}{0.78} & \pmt{230.60}{3.32}\\
DCCL-Seg \citep{yu2025semi}   & \pmt{85.53}{0.69} & \pmt{85.90}{0.62} & \pmt{78.36}{2.50}  & \pmt{75.47}{0.84} & \pmt{79.41}{0.75} & \pmt{212.35}{3.40}\\
DPFR \citep{yu2026dpfr}          & \pmt{86.74}{0.68} & \pmt{87.07}{0.60} & \pmt{73.21}{2.35}  & \pmt{80.43}{1.41} & \pmt{83.19}{0.94} & \pmt{197.89}{3.15}\\
\midrule
FS \citep{gu2019net}           & \pmt{89.75}{0.80} & \pmt{90.93}{0.66} & \pmt{55.43}{2.37}  & \pmt{89.49}{0.68} & \pmt{90.59}{0.78} & \pmt{125.68}{2.55}\\
\bottomrule
\end{tabular*}
\end{table*}

\begin{table*}[!tbp]
\centering
\caption{Sensitivity of the test gain to the instance post-processing rule (BCP, framework schedule, 1/8 labelled, 16 paired runs on identical probability maps). Each block varies one setting around the validation-selected rule (marked $^{\ast}$): on CRAG the watershed with $\tau = 0.5$ and minimum area 2400~px, on GlaS the released DPFR rule with minimum area 1290~px. O.F1: mean of \Method{}; $\Delta$: \Method{} minus ImageNet [95\% CI]; $n$: runs with $\Delta > 0$ (of 16); --: not evaluated.}
\label{tab:ppsens}
\small
\begin{tabular*}{\textwidth}{@{\extracolsep{\fill}}lcccccc@{}}
\toprule
 & \multicolumn{3}{c}{Watershed} & \multicolumn{3}{c}{Released DPFR rule}\\
\cmidrule(lr){2-4}\cmidrule(l){5-7}
Setting & O.F1 (\%) & $\Delta$ O.F1 [95\% CI] & $n$ & O.F1 (\%) & $\Delta$ O.F1 [95\% CI] & $n$\\
\midrule
\multicolumn{7}{@{}l}{\textbf{CRAG}: minimum area (px); watershed with $\tau = 0.5$}\\
20            & 71.0 & $+$1.62 [$-$0.43, $+$3.66] & 12 & 71.6 & $+$2.06 [$+$0.36, $+$3.77] & 13\\
100           & 73.9 & $+$1.95 [$+$0.40, $+$3.49] & 14 & 73.8 & $+$1.96 [$+$0.41, $+$3.52] & 14\\
200           & 75.5 & $+$2.08 [$+$0.71, $+$3.44] & 14 & 75.3 & $+$2.08 [$+$0.73, $+$3.44] & 14\\
400           & 77.7 & $+$2.03 [$+$0.80, $+$3.27] & 14 & 77.5 & $+$2.09 [$+$0.85, $+$3.33] & 15\\
800           & 79.8 & $+$1.55 [$+$0.62, $+$2.48] & 14 & 79.4 & $+$1.55 [$+$0.59, $+$2.52] & 14\\
1200          & 81.1 & $+$1.29 [$+$0.40, $+$2.19] & 13 & 80.6 & $+$1.43 [$+$0.55, $+$2.31] & 13\\
1600          & 81.7 & $+$1.20 [$+$0.37, $+$2.02] & 12 & 81.0 & $+$1.33 [$+$0.48, $+$2.18] & 14\\
2400          & 82.4$^{\ast}$ & $+$1.31 [$+$0.54, $+$2.08] & 13 & 81.5 & $+$1.33 [$+$0.57, $+$2.09] & 13\\
3200          & 82.6 & $+$1.18 [$+$0.38, $+$1.99] & 13 & 81.5 & $+$1.24 [$+$0.42, $+$2.05] & 13\\
4800          & 82.0 & $+$1.20 [$+$0.34, $+$2.07] & 11 & 79.9 & $+$1.29 [$+$0.48, $+$2.11] & 12\\
\addlinespace
\multicolumn{7}{@{}l}{\textbf{CRAG}: watershed marker threshold $\tau$; minimum area 2400 px}\\
$\tau = 0.6$  & 82.1 & $+$1.23 [$+$0.43, $+$2.02] & 13 & -- & -- & --\\
$\tau = 0.7$  & 80.1 & $+$0.67 [$-$0.52, $+$1.86] & 11 & -- & -- & --\\
$\tau = 0.8$  & 77.7 & $+$1.03 [$-$0.24, $+$2.31] & 9  & -- & -- & --\\
$\tau = 0.9$  & 73.3 & $+$1.68 [$-$0.32, $+$3.68] & 11 & -- & -- & --\\
\midrule
\multicolumn{7}{@{}l}{\textbf{GlaS}: minimum area (px)}\\
0             & -- & -- & -- & 73.1 & $+$0.07 [$-$3.12, $+$3.26] & 9\\
200           & -- & -- & -- & 81.4 & $+$0.31 [$-$1.27, $+$1.90] & 9\\
400           & -- & -- & -- & 83.9 & $+$0.44 [$-$0.85, $+$1.74] & 11\\
800           & -- & -- & -- & 86.4 & $+$0.51 [$-$0.57, $+$1.59] & 11\\
1290          & -- & -- & -- & 87.3$^{\ast}$ & $+$0.51 [$-$0.51, $+$1.53] & 10\\
2000          & -- & -- & -- & 87.0 & $+$0.42 [$-$0.55, $+$1.39] & 10\\
3000          & -- & -- & -- & 85.0 & $+$0.34 [$-$0.37, $+$1.05] & 11\\
4500          & -- & -- & -- & 81.5 & $+$0.15 [$-$0.51, $+$0.81] & 9\\
\bottomrule
\end{tabular*}
\end{table*}

\paragraph{Auxiliary loss} The auxiliary term of the ablation predicts stride-16 Phikon-v2 tokens of the BCP mixtures from the student's layer3 features through a separate predictor, using frozen batch-normalisation statistics for this pass, block masks as in stage~1 and a weight ramped up over the first 10\% of training.

\paragraph{Linear probe} For each encoder, the stride-16 features of eight random $448\times448$ crops per training image are extracted once with frozen weights. A batch-normalised $1\times1$ convolution is trained on them with cross-entropy against the ternary labels, after bilinear upsampling of its logits to the input resolution, for 2{,}000 AdamW steps (learning rate $10^{-3}$, weight decay $10^{-4}$), and evaluated with tiled inference on the validation images. The probe uses the annotations of every training image, so that it measures the information present in each frozen encoder rather than the effect of label scarcity. All encoders are probed on the same crop draw. The primed and BCP-trained encoders receive intensities scaled to $[0,1]$, as in their training, and the ImageNet and I-JEPA encoders receive ImageNet-standardised inputs; the BCP-trained encoder is the student encoder of an ImageNet-initialised BCP model trained with 1/8 of the images labelled.

\paragraph{In-domain I-JEPA} The I-JEPA encoder adapts I-JEPA \citep{assran2023ijepa} to ResNet34. It starts from ImageNet weights and is trained for 10{,}000 updates (batch 64, AdamW, learning rates $10^{-4}$ for the encoder and $5\times10^{-4}$ for the predictors) on 4{,}077 unannotated tiles from the GlaS and CRAG training images, with multi-block masks on the stride-32 grid (four targets of scale 0.15--0.2). Transformer predictors at strides 8, 16 and 32 regress the layer-normalised features of an EMA target encoder (momentum $0.996\rightarrow1$) at the masked positions, with an additional dense loss at visible positions. One encoder serves both datasets.

\paragraph{Task-time feature distillation} In this four-run validation experiment (runs 1--4), ImageNet-initialised BCP was trained with an additional loss on every mixed batch: the student's encoder up to layer3 regressed the stride-16 Phikon-v2 tokens of the full image through a convolutional predictor (smooth-$\ell_1$, weight 1, ramped over the first 10\% of training), on all cells and without masking. Post-processing was selected on validation for each arm. Mean validation O.F1 was 84.88\% on GlaS and 78.23\% on CRAG, \RegFOneDistillAbs{} points below BCP.

\paragraph{Shared encoder} The shared encoder of \cref{tab:ablation} (row 5) was pretrained once, with the stage-1 settings unchanged, on the pooled training images of GlaS and CRAG, and used for all runs on both datasets.

\paragraph{Frozen Phikon-v2 network} The frozen Phikon-v2 backbone feeds hidden states of layers 6, 12, 18 and 24 to a progressive upsampling head with group normalisation (\PHHeadParams M trainable parameters, \PHHeadGMACs{} GMACs per tile). The head is trained with BCP on the annotated and unannotated images of runs 1--8 for 2{,}000 (GlaS) or 3{,}000 (CRAG) steps, a quarter of them on annotated mixtures only, with the CE-Net's augmentation and validation-based checkpoint selection, and it is evaluated with the same tiling, eight-view TTA and post-processing as the CE-Net.

\paragraph{The input convention gives neither arm an advantage during training, for three reasons:}
\begin{itemize}
\item conv1 feeds bn1 directly, and in training mode bn1 normalises each channel with batch statistics. The difference between RGB/255 and mean/std input is a per-channel affine map (std 0.229/0.224/0.225, nearly uniform), which bn1 removes at the first layer.
\item BCP generates pseudo-labels with the EMA teacher in training mode (batch statistics), and the teacher is initialised from the best student of a 250-epoch labelled warm-up. By then the running statistics of both arms have been re-estimated on H\&E crops throughout training.
\item At the end of the warm-up the two arms are within 1.2 points of validation IoU (Fig. 3); they separate after unlabelled crops enter training.
The linear probe gives the ImageNet encoder its native mean/std input, so the probe gap (67.5/57.6 vs 83.8/78.7 gland-interior IoU, GlaS/CRAG) is a representation effect and not an input-convention effect.
\end{itemize}
Where running statistics do matter is eval-mode validation in the first warm-up epochs, which feeds checkpoint selection only through the warm-up best. The AdaBN control in E1 closes this point directly.

\end{document}